\documentclass[10pt,twocolumn,letterpaper]{article}

\usepackage{cvpr}

\usepackage{booktabs,makecell, multirow, tabularx}
\usepackage{colortbl}
\usepackage{placeins}
\usepackage{stfloats}

\usepackage{microtype}

\usepackage{xspace}
\newcommand{\methodname}{StreetWorld\xspace}

\usepackage{amssymb}

\usepackage{pifont}
\newcommand{\cmark}{\ding{52}}
\newcommand{\xmark}{\ding{56}}
\DeclareRobustCommand{\pmark}{\ding{52}\kern-0.7em\ding{56}}

\newcommand{\PAR}[1]{\vskip2pt \noindent{\bf #1~}}

\definecolor{colorfirst}{RGB}{255,179,179}
\definecolor{colorsecond}{RGB}{255,211,153}
\definecolor{colorthird}{RGB}{255,242,153}

\newcommand{\cellfirst}{\cellcolor{colorfirst}}
\newcommand{\cellsecond}{\cellcolor{colorsecond}}
\newcommand{\cellthird}{\cellcolor{colorthird}}

\definecolor{cvprblue}{rgb}{0.21,0.49,0.74}
\usepackage[pagebackref,breaklinks,colorlinks,allcolors=cvprblue]{hyperref}

\title{StreetWorld: A Photorealistic Closed-Loop Simulator for Benchmarking Autonomous Driving}

\author{Lvchang Fu$^1$ \quad Hejiakang Cao$^1$ \quad Futang Zhu$^2$ \quad Yongchen Zai$^2$\thanks{Project leader.} \quad Zhen Yang$^2$\\
Tian Xie$^1$ \quad Hujun Bao$^1$ \quad Xiaowei Zhou$^1$ \quad Sida Peng$^1$\\
$^1$Zhejiang University \quad $^2$BYD New Technology Research Institute
}

\begin{document}
\AddToHook{cmd/@maketitle/after}{\vspace{-12pt}
    \begin{minipage}{\textwidth}
        \centering
        \captionsetup{type=figure}
        \includegraphics[width=0.88\linewidth]{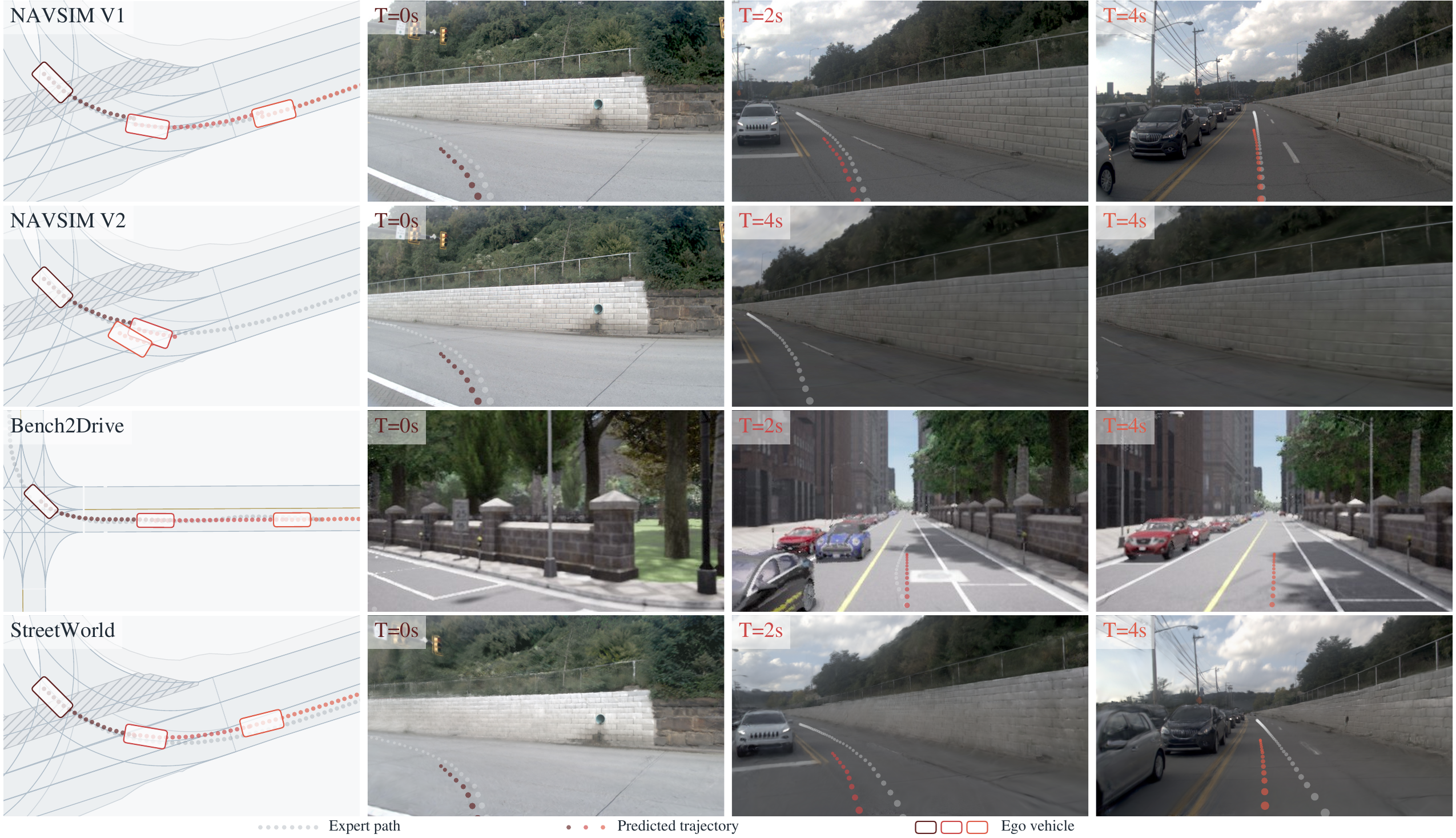}
        \caption{\textbf{Comparison of different benchmark paradigms.}
        Red dots in the image represent predicted trajectories; gray dots represent expert trajectories.
        NAVSIM V1~\cite{navsimv1} only evaluates AD policies on expert trajectories. NAVSIM V2~\cite{navsimv2} additionally evaluates AD policies with a fixed set of synthetic observations pre-generated at candidate locations.
        Bench2Drive~\cite{bench2drive} evaluates AD policies in synthetic scenes, but its observations have a significant domain gap relative to the real world.
        Compared with prior methods, \methodname provides photorealistic closed-loop observations, allowing the agent to interact with the high-fidelity environment.
        }
        \label{fig:teaser}
    \end{minipage}
}
\setcounter{footnote}{1}
\maketitle
\begin{abstract}
\renewcommand{\endabstract}{\par\vspace{12pt}}
This paper aims to develop a comprehensive and photorealistic street simulator for evaluating end-to-end autonomous driving policies in a closed-loop manner.
Existing open-loop and pseudo-simulation benchmarks are insufficient for evaluating the long-term planning and deviation recovery capabilities of autonomous vehicles. While closed-loop benchmarks rely on crafted 3D assets, they typically lack photorealism and real-world complexity.
In this paper, we propose \methodname, a novel closed-loop street simulator for autonomous driving evaluation designed to achieve photorealism, interactivity, scalability, and modularity.
\methodname is built on three core components: a Scene Manager for handling diverse assets and configuring scenarios, a closed-loop simulation framework for agent-environment interaction, and a compatible Env Interface.
Traffic agents are driven by pluggable policies and traffic models.
Another key feature of our simulator is a renderer interface that decouples the scene representation from the simulator core, allowing us to integrate advanced scene representations with an interface file.
We open-source the \methodname benchmark, which consists of over 1,000 Gaussian-based street assets.
The open-loop experiments demonstrate that our simulated environment closely aligns with the real world. We then evaluate 10 end-to-end autonomous driving policies on the \methodname benchmark and obtain novel findings valuable to the development of autonomous driving.
\end{abstract}

\section{Introduction}
\label{sec:intro}

This paper focuses on developing a realistic driving simulator for evaluating end-to-end autonomous driving (AD) policies in closed-loop scenarios.
Evaluating AD policies in real-world environments is the most direct approach, but it is costly and has potential safety risks. Existing paradigms for evaluating AD policies mainly fall into three categories: open-loop methods, pseudo-closed-loop methods, and closed-loop methods.
Fig.~\ref{fig:teaser} demonstrates the features of the main AD benchmark paradigms.

Open-loop benchmarks~\cite{nuscenes, nuplan} evaluate AD policies by measuring the similarity between predicted trajectories and expert trajectories. This approach does not penalize dangerous driving behaviors and only encourages AD policies to output average actions while driving is a task with multiple valid solutions.
NAVSIM~\cite{navsimv1} and NAVSIM V2~\cite{navsimv2} propose pseudo-closed-loop methods that compute closed-loop metrics through short-term simulations, but the results cannot accurately reflect the long-term robustness of AD policies.

Compared with the aforementioned methods, closed-loop street simulators~\cite{carla, metadrive, hugsim} enable a more comprehensive assessment of AD policies by allowing them to interact with the environment.
However, existing closed-loop benchmarks (e.g., CARLA~\cite{carla}, Bench2Drive~\cite{bench2drive}) rely on manually or procedurally created 3D street scenes, which lack realism and complexity compared to real-world scenarios.

Therefore, to effectively and efficiently evaluate AD policies, a street simulator should possess several key characteristics.
1) Realism: it needs to provide photorealistic observations and realistic physical simulation to bridge the sim-to-real gap.
2) Interactivity: AD agents can move freely within the simulator, and other traffic participants can respond to the AD agent's actions.
3) Scalability: AD benchmarking requires large-scale and diverse street scenes to comprehensively evaluate the generalizability of AD policies.
4) Modularity: it should support various AD policy~\cite{hu2023planning, vad, opendrivevla, autovla, epona} settings and scene representations~\cite{3dgs, streetgs,hugp}.

To this end, we propose \methodname, a novel and comprehensive street simulator for evaluating end-to-end AD policies.
It consists of three key components: the Scene Manager, the closed-loop simulation framework, and the Env Interface.
The Scene Manager efficiently handles various assets, including background and object Gaussian models, traffic logs, and HD maps, and it supports the configuration of different simulator parameters.
The closed-loop simulation framework comprises Agent and Environment modules to support physics engines and real-time rendering and facilitate interaction between AD agents and the environment.
Actors and other traffic participants are modeled and driven through pluggable Policy and Controller components.
The Env Interface provides compatibility with various AD agents, enabling evaluation in remote, local, or GUI modes.
Based on the simulator, we built the \methodname benchmark, containing over 1,000 scenario assets reconstructed from the Waymo~\cite{waymo} and nuScenes~\cite{nuscenes} datasets using state-of-the-art (SOTA) 3DGS algorithms~\cite{hugp}.

Another key feature of \methodname is the flexible renderer interface that decouples the scene representation from the simulator core, enabling researchers to easily integrate advanced 3DGS algorithms by writing a simple interface within a few lines of code.
This design allows our simulator to keep pace with the fast iteration of 3DGS algorithms.
In addition, to support realistic physical simulation, we adopt mixed scene representations in which Gaussian primitives are used for rendering, while meshes and bounding boxes facilitate physical interactions between agents, the background, and foreground objects.

We conduct diverse and extensive experiments to evaluate our simulator and end-to-end AD policies.
First, we conduct rigorous open-loop experiments to validate that our simulator is well aligned with reality.
Then, we implement ten AD policies and evaluate them on our \methodname nuScenes benchmark~\cite{nuscenes, opendrivevla, autovla, epona}, yielding new insights into end-to-end autonomous driving.
However, the results show that although these AD policies perform well on open-loop metrics, they still lack the comprehensive ability to balance safety, efficiency, and comfort while driving to the destination.
There is still significant room for improvement in the closed-loop driving robustness of AD policies.

\section{Related Work}
\label{sec:relwork}

\begin{table*}[!t]
\centering
\caption{\textbf{Comparison of AD benchmarks.} \cmark{} and \xmark{} indicate supported and unsupported features, respectively.
Existing benchmarks fail to provide high-fidelity images while supporting closed-loop simulation. \methodname supports photorealistic closed-loop simulation with high configurability. It allows users to configure simulation frequencies, camera parameters, vehicle dynamics, etc., facilitating the integration and evaluation of various AD policies.
}
\label{tab:benchmark_comparison}
\footnotesize
\setlength{\tabcolsep}{2.5pt}
\renewcommand{\arraystretch}{1.15}
\begin{tabularx}{\textwidth}{@{}l|*{5}{>{\centering\arraybackslash}X}@{}}
\toprule
\textbf{Dimension} & \makecell{\textbf{nuScenes}\\\cite{nuscenes}} & \makecell{\textbf{nuPlan}\\\cite{nuplan}} & \makecell{\textbf{NAVSIM}\\\cite{navsimv1,navsimv2}} & \makecell{\textbf{Bench2Drive}\\\cite{bench2drive}} & \makecell{\textbf{\methodname}\\(Ours)} \\
\midrule
Sensor closed-loop & \xmark & \xmark & \xmark & \cmark & \cmark \\
Configurable & \xmark & \xmark & \xmark & \cmark & \cmark \\
Photorealism & \cmark & \cmark & \cmark & \xmark & \cmark \\
Data frequency & 2/12~Hz & 2/10~Hz & 2/10~Hz & Configurable & Configurable \\
\bottomrule
\end{tabularx}
\end{table*}

\begin{table*}[!t]
\centering
\caption{\textbf{Comparison of driving simulators.} GS denotes Gaussian splatting~\cite{3dgs}, and VM denotes a video model. AlpaSim* is the VM variant. \cmark{}, \pmark{}, and \xmark{} indicate supported, partially supported, and unsupported features, respectively.
Our simulator is designed for high scalability, supporting seamless integration of large-scale assets from multiple datasets.
Our default renderer enables real-time photorealistic rendering while avoiding the inconsistencies of video-based models. The extensibility of our renderer also supports hybrid rendering of Gaussians and meshes, as well as multi-modal rendering of LiDAR point clouds, depth maps, etc.
}
\label{tab:simulator_capabilities}
\footnotesize
\setlength{\tabcolsep}{2.5pt}
\renewcommand{\arraystretch}{1.15}
\begin{tabularx}{\textwidth}{@{}l|*{8}{>{\centering\arraybackslash}X}@{}}
\toprule
\textbf{Dimension} & \makecell{\textbf{CARLA}\\\cite{carla}} & \makecell{\textbf{MetaDrive}\\\cite{metadrive}} & \makecell{\textbf{HUGSIM}\\\cite{hugsim}} & \makecell{\textbf{RealEngine}\\\cite{realengine}} & \makecell{\textbf{DriveArena}\\\cite{drivearena}} & \makecell{\textbf{AlpaSim}\\\cite{alpasim}} & \makecell{\textbf{AlpaSim*}\\\cite{alpasim}} & \makecell{\textbf{\methodname}\\(Ours)} \\
\midrule
Scene representation & Mesh & Mesh & GS + Mesh & GS + Mesh & VM & GS & VM & GS + Mesh \\
Large-scale assets & \cmark & \cmark & \xmark & \xmark & \cmark & \cmark & \cmark & \cmark \\
Consistency & \cmark & \cmark & \cmark & \cmark & \xmark & \cmark & \xmark & \cmark \\
Extensibility & \cmark & \cmark & \xmark & \xmark & \xmark & \cmark & \cmark & \cmark \\
Photorealism & \xmark & \xmark & \cmark & \cmark & \cmark & \cmark & \cmark & \cmark \\
Real-time simulation & \cmark & \cmark & \cmark & \cmark & \xmark & \cmark & \xmark & \cmark \\
Physics engine & Chaos & Bullet & \xmark & \xmark & \xmark & \xmark & \xmark & Bullet \\
Realistic terrain & \cmark & \cmark & \pmark & \xmark & \xmark & \pmark & \cmark & \cmark \\
Simulation frequency & Configurable & Configurable & Configurable & 2~Hz & 2~Hz & Configurable & 3.75~Hz & Configurable \\
Synchronization mode & Sync / Async & Sync & Sync & Sync & Sync & Sync & Sync & Sync / Async \\
\bottomrule
\end{tabularx}
\end{table*}

\PAR{AD Benchmark.}
Current end-to-end AD benchmarks can be categorized into three types: open-loop, pseudo-closed-loop, and closed-loop.
Tab.~\ref{tab:benchmark_comparison} summarizes the benchmark capabilities.
Open-loop benchmarks providing rich sensor observations and annotations~\cite{nuscenes, waymo, kitti} measure driving performance using the average displacement error (ADE) between predicted and recorded trajectories, with higher trajectory similarity indicating better driving performance.
This paradigm overlooks the multimodality of driving behaviors, potentially encouraging mode averaging. Moreover, it cannot detect potential hazards or evaluate agents' ability to recover from mistakes.
To address these limitations, NAVSIM~\cite{navsimv1, navsimv2} proposes a pseudo-closed-loop approach. NAVSIM V1~\cite{navsimv1} places predicted trajectories on the map for short-term simulation, allowing it to detect dangerous behaviors over short horizons.
NAVSIM V2~\cite{navsimv2} further introduces the concept of pseudo-simulation by sampling around open-loop trajectories and using 3D Gaussians~\cite{3dgs} for data augmentation. This approach can further evaluate AD agents' generalizability to out-of-distribution scenarios.
However, this approach still does not consider error accumulation or the robustness of the entire driving process.
Existing sensor-based closed-loop AD benchmarks~\cite{carla, bench2drive} mainly rely on CG-based driving simulators with manually modeled 3D scenes. The high cost of scene construction makes it challenging to meet large-scale evaluation requirements, and there also remains a significant domain gap between synthetic scenarios and real-world environments.

\PAR{Driving Simulator.} To advance closed-loop training and evaluation in driving environments, various driving simulators have been developed. Tab.~\ref{tab:simulator_capabilities} compares the capabilities of existing driving simulators. CARLA~\cite{carla} builds textured 3D street scenes, yet its hand-crafted modeling results in high development costs and offers limited diversity. MetaDrive~\cite{metadrive} adopts procedural generation to scale scenario diversity but falls short in both scene complexity and visual realism, leaving a significant sim-to-real gap.

Many advanced driving simulators~\cite{unisim, neuroncap,hugsim,yan2024oasim} adopt neural scene representations~\cite{mildenhall2020nerf} to enhance realism. UniSim~\cite{unisim} and NeuroNCAP~\cite{neuroncap} represent urban scenes using NeRF to produce realistic street views. HUGSIM~\cite{hugsim} builds the first 3DGS-based driving simulator, addressing lane ambiguity in novel views with a ground model and simulating vehicle kinematics via a unicycle model. These simulators remain architecturally limited, as their communication, simulation, and rendering components are tightly coupled, making them difficult to scale and extend.
AlpaSim~\cite{alpasim} proposes a modular driving simulator based on 3DGUT~\cite{3dgut} and open-sources large-scale NuRec assets~\cite{3dgut}. However, its limited configurability makes it difficult to benchmark diverse existing end-to-end AD policies with minimal setup.

\begin{figure*}[t]
    \centering
    \includegraphics[width=1\linewidth]{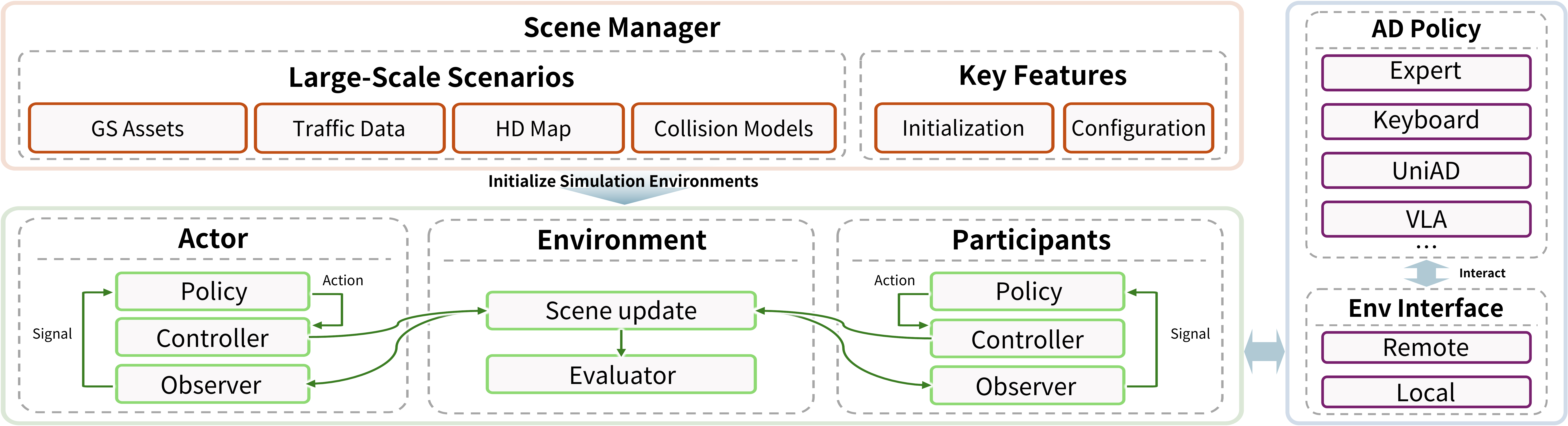}
    \caption{
        \textbf{Overview of \methodname.}
\methodname is composed of three key modules: the Scene Manager, the closed-loop simulation framework of agents, and the Env Interface.
The Scene Manager is equipped with two key features. The initialization feature loads and parses critical scenario assets. The configuration feature controls scenario and simulation settings.
During simulation, the Actor and Participants manage the ego agent and other traffic entities, respectively.
Both types of agents perceive the scenario from the Environment via their Observer modules, infer actions via the Policy modules, and execute these actions through each entity's Controller.
The Environment collects actions from all agents, performs physics simulation, and computes metrics through a configurable Evaluator.
During evaluation, external AD policies interact with the simulator through the Env Interface.
    }
    \label{fig:pipeline}
\end{figure*}

\section{Method}
\label{sec:method}

In this section, we begin by introducing the overall frontend architecture of \methodname and then elaborate on its key module designs.
Following that, we briefly discuss the extensibility of \methodname. By decoupling the Gaussian renderer from the simulator core, our framework remains adaptable to future advancements in novel view synthesis.
Finally, we describe the backend scene representation of \methodname.

\subsection{Architecture Design}
\label{sec:arch}
Fig.~\ref{fig:pipeline} illustrates the simulation workflow of \methodname.
To organize large-scale reconstructed data, the Scene Manager provides interfaces for the setup of scenario assets.
During initialization, it parses 3D assets and traffic data and then delivers them to the Environment.
In the simulation routine, three modules are involved, each attaching specific components based on its role.
The Actor and Participants manage the ego vehicle and other traffic agents, respectively, while the Environment is responsible for external interactions and step simulation.

At each timestep, the Actor and Participants perceive scenario signals (\eg, rendered images and vehicle kinematic states) via their attached Observer modules.
Subsequently, the Policy module processes these observations or external inputs to calculate control actions, \ie, throttle, brake, and steering angle.
The resulting control actions are then sent to the Controller to update objects' physical states in the Bullet physics engine (\eg, engine forces or vehicle poses).
After all actions have been processed, the Environment invokes the physics engine to execute a single simulation step.

During simulation, the external agent loop supplies ego actions (\eg, steering angle and throttle or predicted waypoints) to the Environment, while Participants act based on their policies.
The Environment tracks the metric using the pluggable metric model and outputs the next observation from the Actor to the external agent for planning.

\subsection{Scene Manager}
\label{sec:scene_mgr}
To comprehensively validate the robustness of AD agents through closed-loop driving, simulators must be equipped with the capacity to support evaluation on extensive data.

We tackle this requirement by introducing a Scene Manager, a dedicated module for managing a large number of Gaussian scenes.
It abstracts the loading and dispatch of diverse data modalities, including Gaussian- or mesh-based model assets, ego-vehicle states, traffic flow data, and scenario-level metadata.
When the Environment is instantiated, the Scene Manager preloads lightweight metadata for all scenarios (\eg, traffic data), trading off modest memory usage for reduced I/O overhead.
At the scene initialization stage, the primary role of the Scene Manager is to load Gaussian background and foreground assets.

\subsection{Closed-Loop Simulation of Agents}
\label{sec:env}

\label{sec:agent}

A key insight in our architectural design is that both the ego vehicle and other traffic entities are autonomous agents sharing the same perception-planning-control paradigm.
Both categories differ only in their concrete control logic.
However, prior simulation platforms such as MetaDrive~\cite{metadrive} treat these two categories with two distinct manager classes.
This separation introduces unnecessary complexity in the environment and hinders scalability when adapting to diverse simulation settings.

Motivated by this observation, we abstract a unified Agent class, which provides an interface for the Environment to spawn and manage interactive entities.
This unified design significantly reduces the complexity of agent control logic within the Environment.
To support end-to-end evaluation workflows, each agent is instantiated and named either an Actor or a Participant, managing the ego vehicle or an individual traffic entity, respectively.

While all agents share the same interface, they differ in their physical dynamics and modalities of environmental perception (\eg, Gaussian-rendered images and HD maps). Furthermore, an ego agent acts based on external control signals, while participants are actuated by rule-based heuristics.
To support this diversity in the unified Agent model, we adopt a modular structure built on three core components: Observer, Policy, and Controller.
Each agent is instantiated by composing these components to model role-specific behaviors.

\PAR{Observer.} We provide five built-in observer modules to support diverse perceptual modalities.
The most critical is the Gaussian Observer, which maintains the configurable camera parameters and retrieves high-fidelity multi-modal images from the Gaussian renderer.
The remaining observers provide navigation information and kinematic states, as detailed in Sup.~\ref{sec:supp_component_details}.

\PAR{Policy.} We implement seven default policies.
Four of them are used to preprocess and forward external actions (\eg, from a keyboard or vision-language-action (VLA) models) to the agent, enabling external agentic control.
We also provide a Replay Policy and two types of IDM policies to produce realistic traffic flows on the street. Details are in Sup.~\ref{sec:supp_component_details}.

\PAR{Controller.} The Controller component defines the configurable kinematic and collision parameters of each traffic entity, including mass, friction, torque, and collision geometry.
It is responsible for registering and actuating the entity in the underlying Bullet physics engine to achieve realistic motion and accurate collision handling.

This high degree of programmability allows developers to customize participant interaction logic and simulate more realistic, human-like traffic.

\subsection{Env Interface}
To support flexible and efficient evaluation in autonomous driving scenarios, we follow common practice and encapsulate the simulator as an OpenAI Gym~\cite{gym} environment.
The Environment controls the simulation and decision-making routine and provides agents with the requested observations.

The Environment exposes standard \texttt{reset} and \texttt{step} interfaces to external inference loops.
The \texttt{reset} interface is responsible for switching resources between episodes.
The \texttt{step} interface executes a single simulation step and provides feedback to the external agent.
It wraps the simulation pipeline and orchestrates the data flow between the Agent and the Environment.
Benefiting from the continuity of the Gaussian-based representation and the accuracy of the Bullet physics engine, our framework supports simulation at arbitrary frequencies.

In addition, we provide an async simulation mode similar to CARLA~\cite{carla}, as listed in Tab.~\ref{tab:simulator_capabilities}. In the real world, time does not wait for the policy to complete inference. In async mode, the simulation of the environment progresses in real time. While the external end-to-end policy infers actions, the simulation continues asynchronously. This mode better reflects real-world deployment conditions.

\subsection{Renderer Interface}
\label{sec:gs_api}
Existing simulators~\cite{metadrive, carla, hugsim, unisim, vid2sim} often embed their rendering engine deeply within the internal implementation.
In the context of the rapidly evolving Gaussian-based representations, such coupling hinders developers from adopting customized Gaussian variants in simulation environments.

In contrast, \methodname decouples the Gaussian renderer from the simulator core.
The simulator synthesizes images through the Renderer interface.
During Environment initialization, developers are expected to define a customized Renderer interface with four functions.
1) \texttt{load\_meta}: Parses and loads metadata, such as calibration and scene configuration descriptors.
2) \texttt{load\_model}: Loads the pretrained Gaussian model to VRAM.
3) \texttt{update}: Updates rigid-body transformations for dynamic objects in the Gaussian scene, ensuring synchronization with the physics engine.
4) \texttt{render}: Receives camera poses and renders multi-modal Gaussian splatted images.

In Sup.~\ref{sec:supp_renderer_variants}, we present examples of end-to-end simulation using scenes reconstructed with different Gaussian methods.

\subsection{Backend Scene Representations}
\label{sec:repr}

We adopt 3DGS~\cite{3dgs, hugp} as the fundamental scene representation in \methodname, owing to its superior rendering quality and efficiency, and integrate mesh and box primitives to support physics simulation.
Our simulator leverages the renderer interface described in Sec.~\ref{sec:gs_api} to incorporate the latest advancements in 3DGS technology.
We also develop an enhanced 3DGS renderer based on HUGP~\cite{hugp} to support dynamic scene modeling and interactive rendering.

Specifically, HUGP has two inherent limitations in real-time interactive rendering.

First, HUGP is designed to render a mixture of 3D and 4D Gaussians~\cite{3dgs, 4dgs}, yet does not support real-time rendering of multi-camera images.
Second, due to the sparsity of view coverage in driving logs, HUGP struggles to accurately synthesize novel views along extrapolated trajectories.

Inspired by previous methods~\cite{fast_gauss, gsplat}, we develop a parallel rendering pipeline for \methodname that supports parallel multi-view rendering at 70+ FPS with camera-specific intrinsics.
To address the second limitation, we provide HUGP with novel-view RGB and depth supervision generated by PromptDA~\cite{promptda} with a dedicated Gaussian Head decoder.
We give a detailed exposition of the two strategies in Sup.~\ref{sec:supp_fast_renderer} and~\ref{sec:supp_nvs}, respectively.

\begin{figure*}[!t]
    \centering
    \captionsetup{skip=6pt}
    \includegraphics[width=\textwidth]{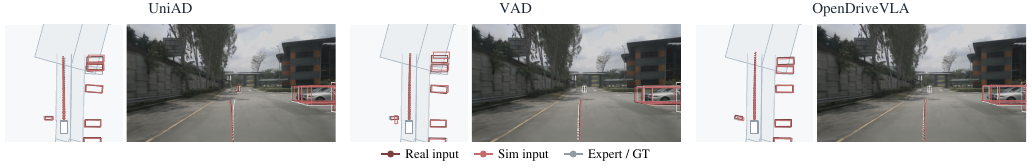}
    \caption{\textbf{Visualization of trajectories.} For each policy, trajectories and 3D boxes predicted from real observations are colored in dark red, while those predicted from simulated observations are colored in light red. Ground truth is colored in gray.}
    \label{fig:open_loop_policy_comparison}
    \vspace{4pt}
\end{figure*}

\PAR{Physics Simulation Support.}
To accurately simulate vehicle kinematics and detect collisions, we integrate the Bullet physics engine into our simulator.
The underlying physics engine shares the same world coordinate system as the Gaussian scene.
The static terrain and all objects are registered in the engine.
Each object in the scene is associated with a bounding box as its collision boundary.
For the terrain, we support two modes.
1) Realistic mode. To enable accurate driving simulation on slopes, we implement a lightweight terrain estimation pipeline that fits a terrain mesh using the spatial coordinates of the ego vehicle and surrounding vehicles. The terrain estimation pipeline are detailed in Sup.~\ref{sec:supp_terrain}.
2) Simplified mode. We only model the ground as an infinite plane, providing a simple approximation for flat scenarios.

This approach can more accurately model vehicle suspension and tire contact, calculating terrain-induced forces and the resulting vehicle motion. In contrast, as shown in Tab.~\ref{tab:simulator_capabilities}, HUGSIM~\cite{hugsim} and AlpaSim~\cite{alpasim} adjust vehicle poses to match the terrain without modeling its effects on vehicle dynamics.

\section{Experiments}
\label{sec:exp}

In the experiments, we first conduct open-loop experiments to evaluate the sim-to-real gap. Then, we evaluate and analyze ten end-to-end AD policies on the \methodname benchmark.

\subsection{Simulator Evaluation}
\label{sec:simulator_evaluation}

\PAR {\methodname Benchmark.}
To comprehensively evaluate end-to-end AD policies, we built the open-source \methodname benchmark. It consists of the nuScenes and Waymo benchmarks, containing over 1,000 street assets reconstructed from the open-loop nuScenes and Waymo datasets using our enhanced Gaussian representation. The scenes cover intersections, turning, lane changes, stopping, and car-following under diverse road and weather conditions.
We categorize the
nuScenes benchmark into 7 dimensions, where each dimension has 2-11 categories, and Waymo benchmark into 4 dimensions, where each dimension has 2-3 categories.
We also provide simulation support for NuRec~\cite{3dgut} assets.

\begin{figure}[!tb]
    \centering
    \captionsetup{skip=6pt}
    \includegraphics[width=\columnwidth]{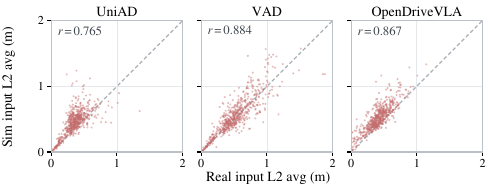}
    \caption{\textbf{Sim-to-real correlation.}
    Each subplot shows the correlation between ADEs with real and simulated observations for an AD policy~\cite{vad, uniad, opendrivevla}.
    Each point represents one scene. The x-axis is ADE with real observations, and the y-axis is ADE with simulated observations.
    $r$ is Pearson's correlation coefficient.}
    \label{fig:open_loop_error_correlation}
    \vspace{4pt}
\end{figure}

\PAR {Sim-to-Real Gap Experiment.}
To quantify how the sim-to-real gap affects AD policy evaluation, we conduct a controlled experiment on the \methodname nuScenes benchmark.
First, we extract open-loop RGB images and kinematic states from the nuScenes dataset. Then, we use iLQR to convert expert trajectories into control actions and collect simulated observations in \methodname at a default simulation frequency of 50\,Hz.
The collected data reflect the combined effects of trajectory-tracking errors, physics simulation inaccuracies, and novel-view rendering quality, allowing a more objective evaluation of the sim-to-real gap.
Then, we form four input groups by pairing real or simulated images with real or simulated kinematic states. To compare the effects of simulated images and kinematic states on policy performance, we feed these four input groups into three AD policies~\cite{vad, uniad, opendrivevla} and compare their ADE.

\begin{table}[!t]
\centering
\captionsetup{skip=6pt}
\footnotesize
\caption{\textbf{Quantitative results of the sim-to-real gap experiment.}
The four columns report the average L2 (m) under different observation combinations.
}
\label{tab:sim2real_gap}
\setlength{\tabcolsep}{3pt}
\begin{tabularx}{\linewidth}{@{}l|*{4}{>{\centering\arraybackslash}X}@{}}
\toprule
 & \multicolumn{4}{c}{Avg. L2 (m)$\downarrow$} \\
\cmidrule(lr){2-5}
Image/State & Real/Real & Sim/Real & Real/Sim & Sim/Sim \\
\midrule
UniAD~\cite{uniad} & 0.341 & 0.442 & 0.385 & 0.428 \\
VAD~\cite{vad} & 0.496 & 0.508 & 0.539 & 0.523 \\
OpenDriveVLA~\cite{opendrivevla} & 0.389 & 0.401 & 0.484 & 0.493 \\
\bottomrule
\end{tabularx}
\vspace{4pt}
\end{table}

As shown in Tab.~\ref{tab:sim2real_gap}, policies that perform well on real data also stably perform well on simulated data.
We also observe that OpenDriveVLA performs better than UniAD with the combination of simulated images and real states, which may be due to OpenDriveVLA being more sensitive to kinematic gaps, while UniAD is more sensitive to visual gaps.
Fig.~\ref{fig:open_loop_error_correlation} suggests that the per-scene ADEs under real and simulated observations are strongly correlated, with an average Pearson correlation coefficient of 0.84 across three policies.
Fig.~\ref{fig:open_loop_policy_comparison} compares the three policies' trajectories and 3D boxes predicted from different observation combinations.
The trajectories predicted from simulated observations are close to those from real observations, and the errors mainly occur at the end of the trajectories.

These results demonstrate that the sim-to-real gap in our benchmark has a small impact on AD policy evaluation.
The sim-to-real gap is further analyzed in the next experiment. We also analyze extrapolated-view quality and tracking accuracy in Sup.~\ref{sec:supp_nvs} and~\ref{sec:supp_tracking}, as they also contribute to bridging the sim-to-real gap..

\begin{table*}[!t]
\centering
\captionsetup{skip=6pt}
\caption{\textbf{Quantitative comparison of reconstruction quality.} We evaluate rendering quality on test frames using PSNR, SSIM~\cite{Wang2004ssim}, and LPIPS~\cite{lpips}. FPS is measured on a single NVIDIA RTX 5090D GPU and averaged over all training and testing frames, with each frame including all camera views. The metrics are averaged over all scenarios. The cell colors indicate the \colorbox{colorfirst}{best} and \colorbox{colorsecond}{second best} results, respectively.
}
\setlength{\extrarowheight}{0.2em}
\begin{tabularx}{\textwidth}{@{}l|*{4}{>{\centering\arraybackslash}X}|*{4}{>{\centering\arraybackslash}X}}
\toprule
\multirow{2}{*}{Method} & \multicolumn{4}{c|}{nuScenes~\cite{nuscenes}} & \multicolumn{4}{c}{Waymo~\cite{waymo}} \\
\cmidrule(lr){2-5}\cmidrule(lr){6-9}
 & PSNR$\uparrow$ & SSIM$\uparrow$ & LPIPS$\downarrow$ & FPS$\uparrow$ & PSNR$\uparrow$ & SSIM$\uparrow$ & LPIPS$\downarrow$ & FPS$\uparrow$ \\
\midrule
HUGSIM~\cite{hugsim} & \cellsecond{23.85} & \cellsecond{0.799} & 0.400 & \cellsecond{11.67} & 27.12 & \cellsecond{0.819} & 0.327 & \cellsecond{9.08} \\
OmniRe~\cite{omnire} & 22.66 & 0.749 & \cellsecond{0.368} & 8.50 & 26.45 & 0.801 & \cellfirst{0.255} & 9.03 \\
StreetGS~\cite{streetgs} & 23.08 & 0.791 & 0.376 & 5.38 & \cellsecond{27.66} & \cellfirst{0.827} & 0.281 & 5.34 \\
Ours & \cellfirst{25.87} & \cellfirst{0.821} & \cellfirst{0.320} & \cellfirst{76.99} & \cellfirst{27.75} & \cellfirst{0.827} & \cellsecond{0.263} & \cellfirst{66.33} \\
\bottomrule
\end{tabularx}
\label{tab:gaussian_comparison}
\vspace{4pt}
\end{table*}

\begin{figure*}[!t]
    \centering
    \captionsetup{skip=6pt}
    \includegraphics[width=\textwidth]{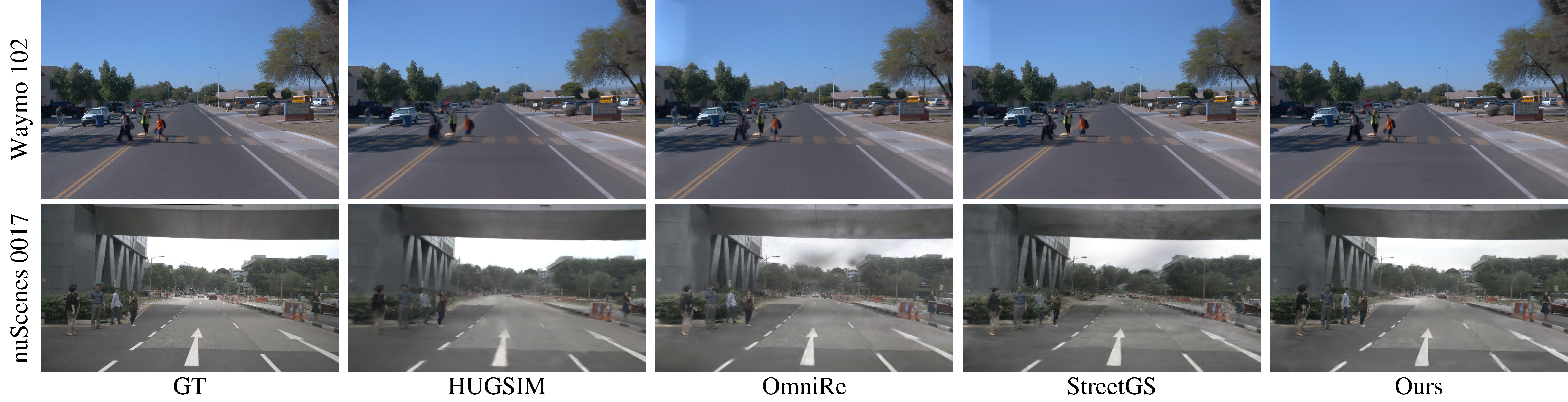}
    \caption{\textbf{Qualitative comparison on the Waymo and nuScenes datasets.} GT denotes the ground-truth image. The first row shows the results on the Waymo dataset, and the second row shows the results on the nuScenes dataset.
    }
    \label{fig:qualitative_nuscenes_waymo}
    \vspace{4pt}
\end{figure*}

\PAR {Rendering Quality.} We compare our renderer with prior methods~\cite{streetgs, omnire, hugsim} on the Waymo Open Dataset~\cite{waymo} and nuScenes~\cite{nuscenes}. We randomly select 4 scenarios from each dataset. Each scenario has a duration of 20 seconds. We select every 10th frame for testing and the remaining frames for training. Each frame contains five camera views for Waymo and six for nuScenes.
The results in Tab.~\ref{tab:gaussian_comparison} demonstrate that our Gaussian representation achieves SOTA rendering quality.
Benefiting from our optimized multi-view rendering algorithm, Our FPS achieves an average speedup of 9.51× over the three baselines.
Fig.~\ref{fig:qualitative_nuscenes_waymo} provides a qualitative comparison of \methodname and other baselines. Our method can more robustly model different types of dynamic objects, which is crucial for reducing the sim-to-real gap.

\begin{table*}[!t]
\centering
\caption{\textbf{Results on the \methodname nuScenes benchmark.} We also report the open-loop average L2 error (m) for reference. The cell colors indicate the \colorbox{colorfirst}{best}, \colorbox{colorsecond}{second best}, and \colorbox{colorthird}{third best} results, respectively.}
\label{tab:ad_policy_benchmark}
\scriptsize
\setlength{\tabcolsep}{2pt}
\renewcommand{\arraystretch}{1.05}
\setlength{\extrarowheight}{0pt}
\begin{tabularx}{\textwidth}{@{}l|c|*{6}{>{\centering\arraybackslash}X}|*{6}{>{\centering\arraybackslash}X}}
\toprule
\multirow{2}{*}{AD policy} & \multicolumn{1}{c|}{Open-loop} & \multicolumn{6}{c|}{Closed-loop: 2\,Hz} & \multicolumn{6}{c}{Closed-loop: 10\,Hz} \\
\cmidrule(lr){2-2}\cmidrule(lr){3-8}\cmidrule(lr){9-14}
 & Avg. L2 (m)$\downarrow$ & RC$\uparrow$ & NC$\uparrow$ & DAC$\uparrow$ & TTC$\uparrow$ & COM$\uparrow$ & RE$\uparrow$ & RC$\uparrow$ & NC$\uparrow$ & DAC$\uparrow$ & TTC$\uparrow$ & COM$\uparrow$ & RE$\uparrow$ \\
\midrule
ST-P3~\cite{stp3} & 1.56 & \cellfirst{63.27} & \cellsecond{64.31} & 94.18 & 37.38 & 65.49 & 19.58 & \cellfirst{62.59} & \cellfirst{60.15} & 94.34 & 37.00 & 58.47 & 20.57 \\
VAD~\cite{vad} & 0.50 & 47.93 & \cellthird{62.77} & 90.20 & \cellthird{40.89} & \cellthird{98.83} & \cellthird{31.96} & 58.22 & \cellthird{56.00} & 93.52 & 33.59 & \cellfirst{99.08} & \cellsecond{40.49} \\
UniAD~\cite{uniad} & \cellfirst{0.34} & \cellsecond{58.44} & 60.00 & 91.24 & 31.46 & 70.53 & 28.71 & 56.49 & 54.62 & 91.88 & 29.40 & 29.73 & 39.66 \\
MomAD~\cite{momad} & 1.11 & 51.31 & 54.77 & 92.09 & 38.36 & 96.18 & 19.20 & \cellsecond{59.59} & 49.38 & \cellsecond{97.17} & 38.49 & 94.94 & 18.90 \\
SparseDrive~\cite{sparsedrive} & 0.51 & \cellthird{55.09} & 50.46 & \cellsecond{95.08} & 40.39 & 97.49 & 17.46 & 41.41 & 39.38 & \cellthird{96.53} & \cellfirst{44.61} & 96.15 & 12.10 \\
GenAD~\cite{genad} & \cellsecond{0.39} & 47.52 & 59.08 & 90.70 & 29.64 & \cellfirst{99.54} & \cellfirst{36.15} & \cellthird{59.24} & \cellsecond{56.62} & 93.06 & 32.20 & \cellthird{98.00} & \cellfirst{41.17} \\
Epona~\cite{epona} & 1.11 & 51.35 & \cellfirst{73.54} & 84.55 & 36.34 & 96.48 & 24.77 & 47.93 & 50.15 & 91.45 & 41.52 & \cellsecond{98.76} & 16.91 \\
OpenDriveVLA~\cite{opendrivevla} & \cellsecond{0.39} & 52.29 & 56.62 & 88.68 & 31.99 & 88.77 & \cellsecond{32.49} & 55.43 & \cellsecond{56.62} & 91.45 & 29.58 & 17.73 & \cellthird{40.09} \\
DiffusionDrive~\cite{diffusiondrive} & \cellthird{0.42} & 52.90 & 46.92 & \cellfirst{95.50} & \cellsecond{46.63} & 98.07 & 16.00 & 39.12 & 37.85 & 95.49 & \cellthird{43.29} & 94.09 & 12.64 \\
AutoVLA~\cite{autovla} & 0.88 & 51.19 & 51.08 & \cellthird{94.92} & \cellfirst{47.39} & \cellsecond{99.36} & 13.22 & 52.27 & 48.62 & \cellfirst{97.29} & \cellsecond{43.43} & 97.79 & 16.76 \\
\bottomrule
\end{tabularx}
\end{table*}

\subsection{AD Evaluation on the Benchmark}
\label{sec:ad_policy_evaluation}
\PAR{Benchmark Setup.}
We evaluate 10 end-to-end AD policies on the \methodname nuScenes~\cite{nuscenes} benchmark.
Policies are evaluated at both 2\,Hz and 10\,Hz.
During evaluation, the simulator provides six $1600\times900$ surround-view RGB images, camera intrinsics and extrinsics, the ego vehicle's kinematic state, and navigation information. Each policy uses the observations as needed and its predicted waypoints are tracked by our iLQR solver.
An episode terminates when the ego vehicle reaches the destination, collides, drives off-road, or times out. The time limit is set to 100\,s.

\PAR{Evaluation Metrics.} To comprehensively evaluate safety, comfort, and overall task performance, we adopt six metrics: No Collision (NC), Drivable Area Compliance (DAC), Time to Collision (TTC), Comfort (COM), Route Completion (RC), and Route Efficiency (RE). NC and DAC characterize basic safety and rule compliance, TTC and COM reflect safety and comfort during interaction, and RC measures whether the AD policy can safely reach the destination. Route Efficiency (RE) is the mean route-progress speed normalized by the speed limit of 80\,km/h. We formulate these metrics in Sup.~\ref{sub:metric}.
Unlike NAVSIM~\cite{navsimv1, navsimv2}, we do not construct a comprehensive score, as we believe that the metrics measure different dimensions of AD's ability and are orthogonal, so they should not compensate for each other.

\begin{figure}[t]
    \centering
    \includegraphics[width=\columnwidth]{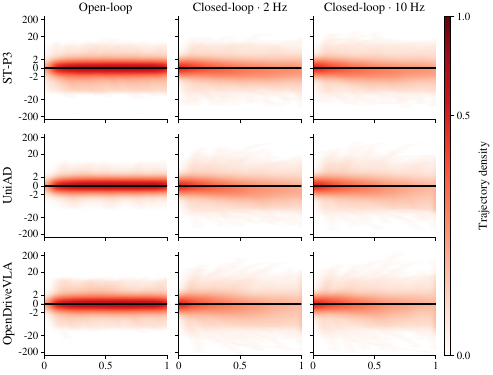}
    \caption{\textbf{Heatmaps of trajectory distributions.} We visualize policy trajectory distributions as heatmaps. The first column shows the distribution of lateral offsets of the predicted trajectories relative to the expert trajectories at each progress value. The second and third columns show the corresponding distributions for the simulated trajectories. Horizontal axes show normalized expert trajectory progress (0--1); vertical axes show signed lateral offset (m).}
    \label{fig:policy_trajectory_distributions}
\end{figure}

\begin{figure}[t]
    \centering
    \includegraphics[width=\columnwidth]{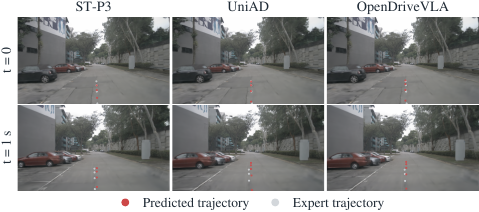}
    \caption{\textbf{Qualitative comparison of closed-loop prediction.}
    The first row shows the predicted and expert trajectories for three policies~\cite{stp3, uniad, opendrivevla} given an initial observation at $t=0$.
    The second row shows the trajectories given a simulated observation after one second of simulation. Red and gray dots show the predicted and expert future trajectories over 3\,s.}
    \label{fig:closed_loop_prediction_case}
\end{figure}

\PAR{Result Analysis.}
The results are listed in Tab.~\ref{tab:ad_policy_benchmark}, with task-specific results in Sup.~\ref{sec:supp_ad_tasks}. We find that there are weak correlations between open-loop metrics and closed-loop metrics across all evaluation dimensions. Although the results at 2\,Hz and 10\,Hz show similar trends, scores at 10\,Hz are 3.39\% lower than those at 2\,Hz on average across dimensions. COM shows the largest drop, at 15.58\%. These results suggest that more frequent policy queries may amplify error accumulation and reduce driving stability. Current AD policies still struggle to balance safety, efficiency, and comfort while driving to the destination robustly.

Interestingly, we notice that ST-P3 performs poorly on the open-loop metric yet overwhelmingly outperforms the other AD policies on RC in closed-loop evaluation. We further compare ST-P3 with OpenDriveVLA and UniAD in Fig.~\ref{fig:closed_loop_prediction_case}. ST-P3 generates less reasonable trajectories than the other two at the beginning but exhibits more stable driving behavior after 1\,s.
We hypothesize that ST-P3 may be less likely to overfit to the open-loop data distribution than UniAD and OpenDriveVLA. The trajectory distributions in Fig.~\ref{fig:policy_trajectory_distributions} are consistent with this hypothesis. In open-loop evaluation, the predicted trajectories of UniAD and OpenDriveVLA are more closely concentrated around the expert trajectories than those of ST-P3. In closed-loop simulation, as their actions gradually shift subsequent observations away from this distribution, their trajectories are concentrated only at the beginning and quickly diverge afterward.

These results show that high-fidelity closed-loop evaluation in \methodname can reveal insights that are difficult to obtain from other benchmarks. Such insights can help identify the deployment limitations of end-to-end AD policies and guide future improvements.

\section{Conclusion}
\label{sec:conclusion}

In this paper, we develop \methodname, a high-fidelity and modular 3DGS-based street simulator.
\methodname comprises three key components: the Scene Manager, the closed-loop simulation framework, and the Env Interface. The Scene Manager enables us to efficiently load large-scale 3DGS assets. Our modular framework controls the simulation data flow between agents and the scene. The Env Interface facilitates AD evaluation. Moreover, our renderer API allows researchers to integrate 3DGS variants into our simulator. We adopt 3DGS and the physics engine to model scene appearance and interactions. We also build a closed-loop benchmark to evaluate AD policies. Extensive experiments demonstrate the significant value of our simulator.

\textbf{Limitations.}
However, our work has certain limitations. Firstly, the fidelity of scene assets depends heavily on the underlying reconstruction algorithm, and failure cases such as incomplete geometry or texture artifacts may introduce an additional sim-to-real gap.
Moreover, current feed-forward Gaussian algorithms are not yet robust enough for dynamic street scenes. We therefore still build our assets by per-scene reconstruction, but this process is time-consuming.
More realistic rendering and efficient reconstruction remain promising directions for future work.

\FloatBarrier

\section*{LLM Usage Statement}
We used OpenAI's GPT primarily to assist with manuscript preparation and selected research tasks.
It helped polish wording, organize ideas, and correct grammatical, punctuation, and typographical errors.
It also assisted us in studying prior work in the field, implementing portions of the code based on algorithms we had designed, and classifying nuScenes scene assets.
We also used it to generate visualizations using relevant models and data in our code repository. We carefully reviewed all results.

\clearpage
\appendix
\maketitlesupplementary
\tolerance=40
In the supplementary material, we describe the backend scene representation (Sup.~\ref{sec:supp_3dgs}) and the agent components (Sup.~\ref{sec:supp_agent_components}).
We then define the evaluation metrics (Sup.~\ref{sub:metric}) and report AD policy performance on different driving tasks (Sup.~\ref{sec:supp_ad_tasks}).

\section{Details on Backend Scene Representation}
\label{sec:supp_3dgs}
\subsection{
    Fast Renderer Implementation.
}
\label{sec:supp_fast_renderer}
For the multiview renderer introduced in Sec.~\ref{sec:repr}, we implement a parallel rendering pipeline based on Fast Gaussian Rasterization~\cite{fast_gauss} and gsplat~\cite{gsplat}.
When we load a scene, we first cache the centers, 3D covariances, and opacities of the static background Gaussians.
For each frame, we project the 4D Gaussians to 3D according to the timestamp and transform the dynamic Gaussians into world coordinates using the object poses. The results are shared across all cameras.
Following gsplat, we use CUDA to perform frustum culling and opacity filtering in parallel across cameras, then compute the depth and color of the visible Gaussians in each view.
After the Gaussians are sorted for each camera, OpenGL reads the sorted Gaussian attributes and the index from shared buffers.
It then renders all camera views with a single call to \texttt{glMultiDrawArraysIndirect}.
The vertex shader uses the draw ID to select the camera, then projects the 3D covariances into the camera's screen space.
The geometry shader uses the Cholesky factorization of the projected covariance to form a quad around the Gaussian ellipse, then passes the Gaussian attributes to the fragment shader to compute per-pixel RGB by alpha blending.
Finally, we use CUDA--OpenGL interoperability to read the batch of images as GPU tensors.

\subsection{Novel View Supervision}
\label{sec:supp_nvs}
\PAR{Implementation Detail.} To improve the extrapolation quality of 3DGS \cite{3dgs}, we predict the images along the extrapolated trajectories by rendering feed-forward Gaussians and take them as extra supervision for optimizing Gaussian representation. The feed-forward Gaussians are generated by PromptDA \cite{promptda} and a fine-tuned Gaussian Head.
PromptDA takes the street image at the original pose and the sparse LiDAR depth prompt as inputs and outputs the DINO \cite{dino} features and a depth image. We feed the extracted features and depth into the Gaussian Head, a feed-forward regressor, to predict a pixel-aligned 3D Gaussian set. Finally, we generate a novel-view image by rendering the predicted Gaussians from a shifted view through the rasterizer. The Gaussian Head is fine-tuned on the Hypersim dataset \cite{hypersim}.
During 3DGS training, we sample novel views starting at iteration 3,000 with a probability of $0.4$. The loss function for novel-view supervision is defined as

\begin{equation}
    \label{eq:loss_function}
    \begin{aligned}
        \mathcal{L} = \mathcal{\lambda}_{1} \mathcal{L}_1 + \mathcal{\lambda}_{2} \mathcal{L}_{\text{D-SSIM}} + \mathcal{\lambda}_{3} \mathcal{L}_{\text{LPIPS}} + \mathcal{\lambda}_{d} \mathcal{L}_{d},
    \end{aligned}
\end{equation}

where $\mathcal{L}_1$ is the $\ell_1$ loss, $\mathcal{L}_{\text{D-SSIM}}$ and $\mathcal{L}_{\text{LPIPS}}$ are the D-SSIM~\cite{3dgs, Wang2004ssim} and LPIPS
\cite{lpips, streetcrafter} losses, and $\mathcal{L}_{d}$ is the $\ell_1$ depth loss. The loss weights $\mathcal{\lambda}_{1}$, $\mathcal{\lambda}_{2}$, $\mathcal{\lambda}_{3}$, and $\mathcal{\lambda}_{d}$ are set to $0.09$, $0.01$, $0.1$ and $ 0.01$, respectively.

\PAR{Experiment}
Complementing the rendering evaluation in Sec.~\ref{sec:simulator_evaluation}, we compare the novel-view quality of our method with dynamic Gaussians for street reconstruction (HUGSIM~\cite{hugsim}, StreetGaussian~\cite{streetgs}, and OmniRe~\cite{omnire}), static feed-forward Gaussians (InfiniSplat V2~\cite{hu2026infinisplatv2}), and generative reconstruction methods (StreetCrafter~\cite{streetcrafter}).
StreetCrafter has only released a model trained on Waymo, so our experiment is conducted on six randomly selected scenes from the Waymo Open Dataset~\cite{waymo}.
For this experiment, we set $\lambda_d$ to $0$.
In Tab.~\ref{tab:waymo_novel_view_fid}, we report each method's Fr\'echet Inception Distance (FID) for novel views by shifting the reconstruction views $3\,\mathrm{m}$ to the left and right.

\begin{figure*}[!t]
    \centering
    \includegraphics[width=\textwidth]{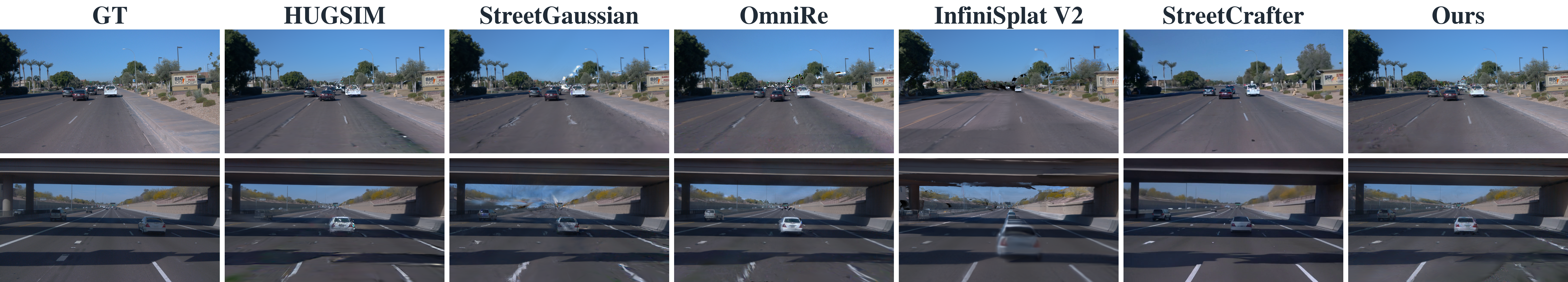}
    \caption{\textbf{Qualitative results on novel views.}
    GT is the ground-truth image at the original pose.
    The first row shows novel views rendered with a $3\,\mathrm{m}$ leftward shift, and the second row shows novel views rendered with a $3\,\mathrm{m}$ rightward shift.}
    \label{fig:nvs}
\end{figure*}

Our method produces highest-quality novel views over the other baselines.
As Tab.~\ref{tab:waymo_novel_view_fid} shows, our method has the lowest FID at these relatively large $3\,\mathrm{m}$ shifts.
Figure~\ref{fig:nvs} visualizes the rendered novel views with $3\,\mathrm{m}$ lateral shifts.
Per-scene optimized Gaussian methods such as StreetGaussian and OmniRe overfit on the training trajectories. HUGSIM's ground model makes the ground somewhat clearer in novel views, although the method's robustness remains limited.
InfiniSplat V2 uses a geometric prior to constrain single-frame feed-forward Gaussians. But in dynamic street scenes, it failed to model moving vehicles or some distant regions of the sky.
StreetCrafter's results appear free of floaters.
But it lacks appearance consistency across a driving sequence, which leads to its increased FID.
Our method combines the advantages of current optimization and feed-forward Gaussian methods. It maintains fidelity at the reconstruction views and provides relatively accurate observations at novel views.

\begin{table*}[!t]
    \centering
    \caption{\textbf{Quantitative results on novel views.}
    Results are averaged over the evaluated scenarios.
    The first row reports FID for a $3\,\mathrm{m}$ leftward shift, and the second row reports FID for a $3\,\mathrm{m}$ rightward shift.}
    \label{tab:waymo_novel_view_fid}
    \small
    \begin{tabular*}{\textwidth}{@{\extracolsep{\fill}}l|rrrrrr@{}}
        \toprule
        Shift & HUGSIM~\cite{hugsim} & StreetGaussian~\cite{streetgs} & OmniRe~\cite{omnire} & InfiniSplat V2 & StreetCrafter~\cite{streetcrafter} & Ours \\
        \midrule
        Left $3\,\mathrm{m}$ & 181.80 & 151.40 & 156.24 & 195.76 & 124.48 & \textbf{121.59} \\
        Right $3\,\mathrm{m}$ & 179.80 & 155.49 & 139.37 & 175.83 & 131.61 & \textbf{121.54} \\
        \bottomrule
    \end{tabular*}
\end{table*}

\FloatBarrier

\subsection{Renderer variant}
\label{sec:supp_renderer_variants}
\begin{figure}[t]
    \centering
    \includegraphics[width=1.0\linewidth]{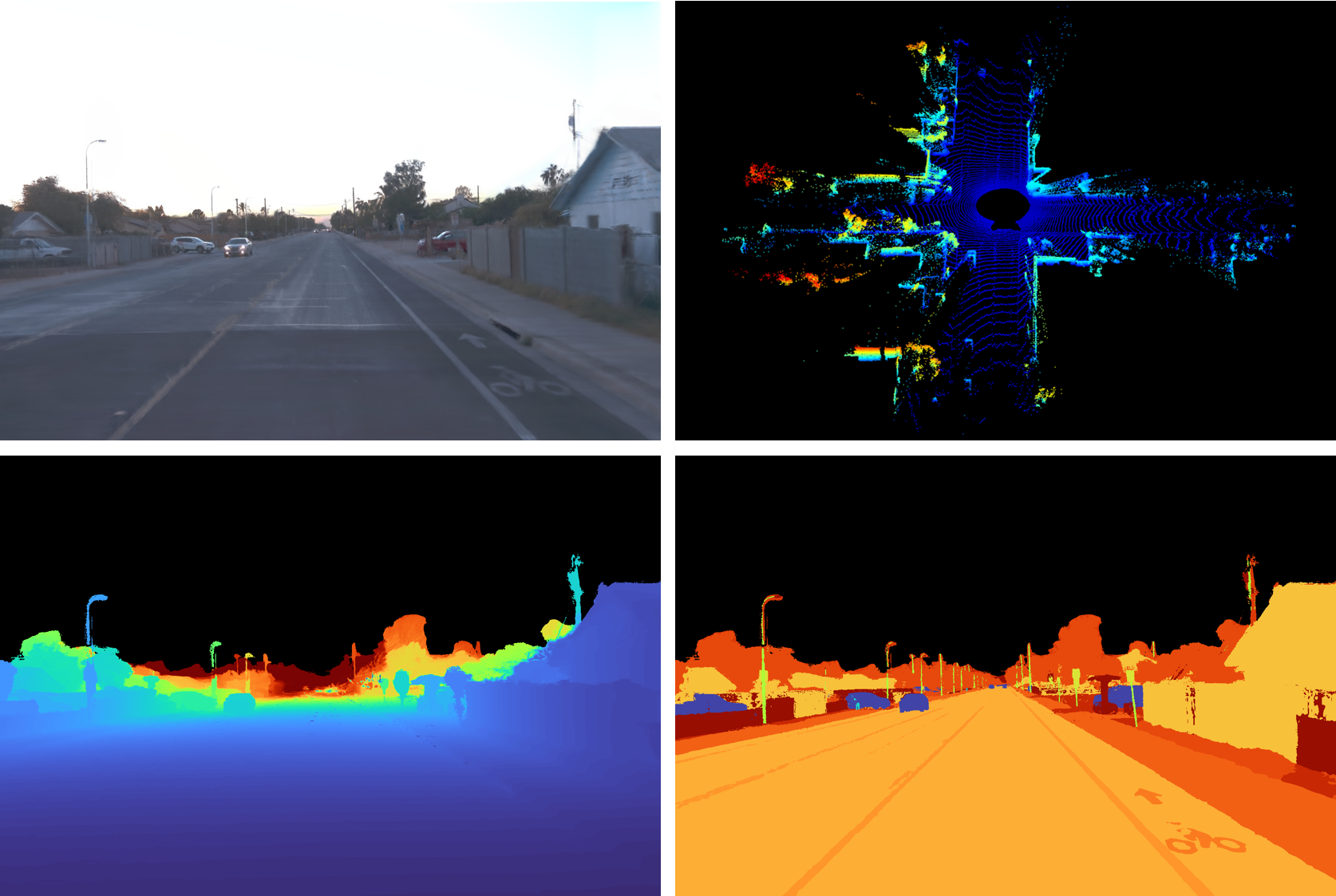}
    \caption{
         \methodname supports multi-modal rendering.
    }
    \label{fig:mm}
\end{figure}

\PAR{Multi-Modal Rendering}
Following the multi-modal Gaussian representation introduced in StreetGaussian \cite{streetgs}, we support simultaneously rendering RGB images, depth maps and semantic maps. Further, by training a LiDAR representation \cite{zhou2024lidarrt} on the same scenario, we are able to provide four observation modalities: RGB images, depth maps, semantic maps and LiDAR point clouds as shown in Fig. \ref{fig:mm}.

\begin{figure}[t]
    \centering
    \includegraphics[width=1.0\linewidth]{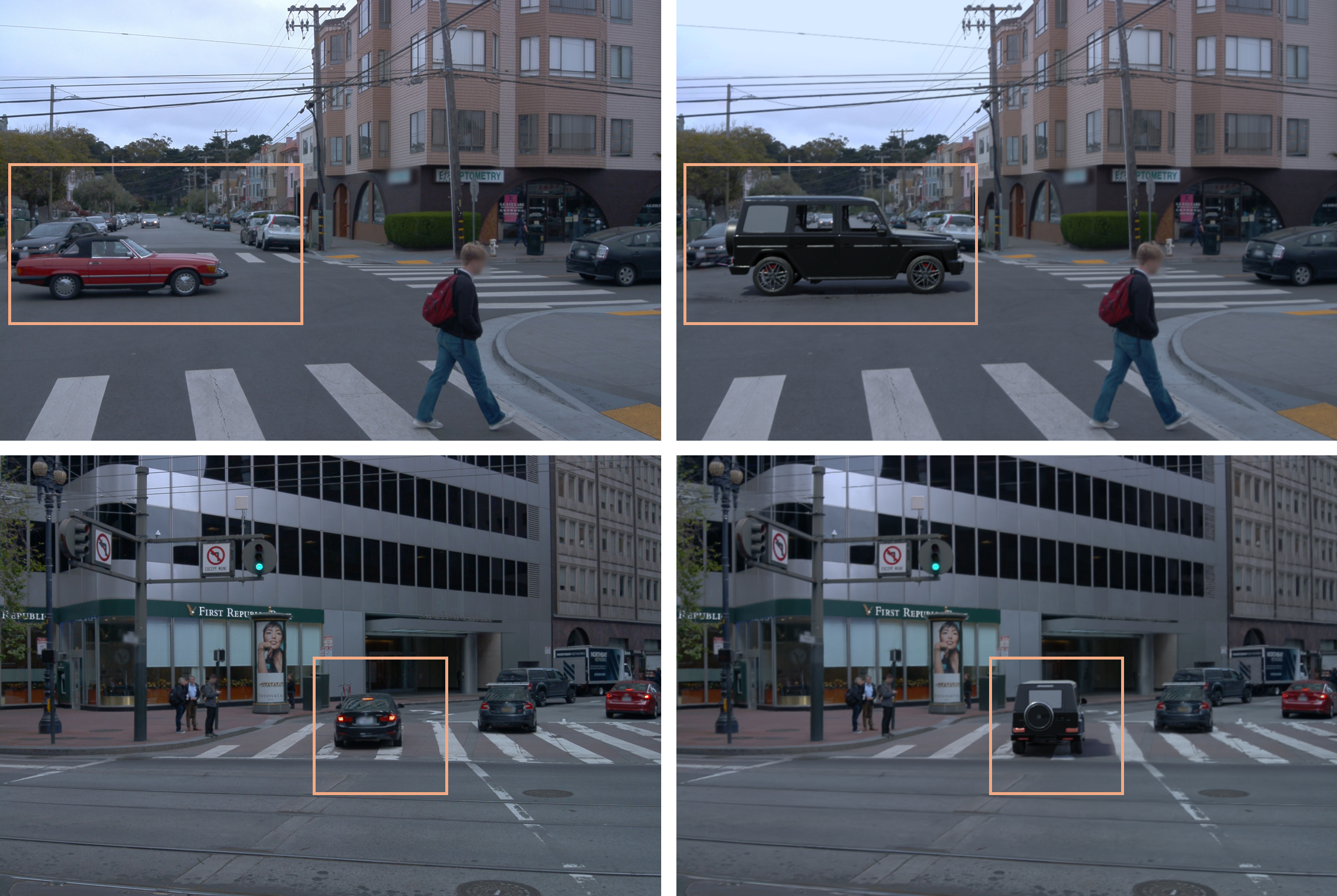}
    \caption{
         \methodname supports inserting mesh-based objects into Gaussian representation. The images in the left column are ground truth images. The images in the right column are rendered images. We replace the vehicles in $\boldsymbol{\textcolor{pink}{\Box}}$ by a mesh-based Jeep.
    }
    \label{fig:gs_mesh}
\end{figure}

\PAR{Gaussian and Mesh Rendering.} We support rendering mesh objects in Gaussian scenes by executing the depth test on the mesh-rendered image and the Gaussian-rendered image as illustrated in Fig. \ref{fig:gs_mesh}.

\begin{figure}[!ht]
    \centering
    \includegraphics[width=\linewidth]{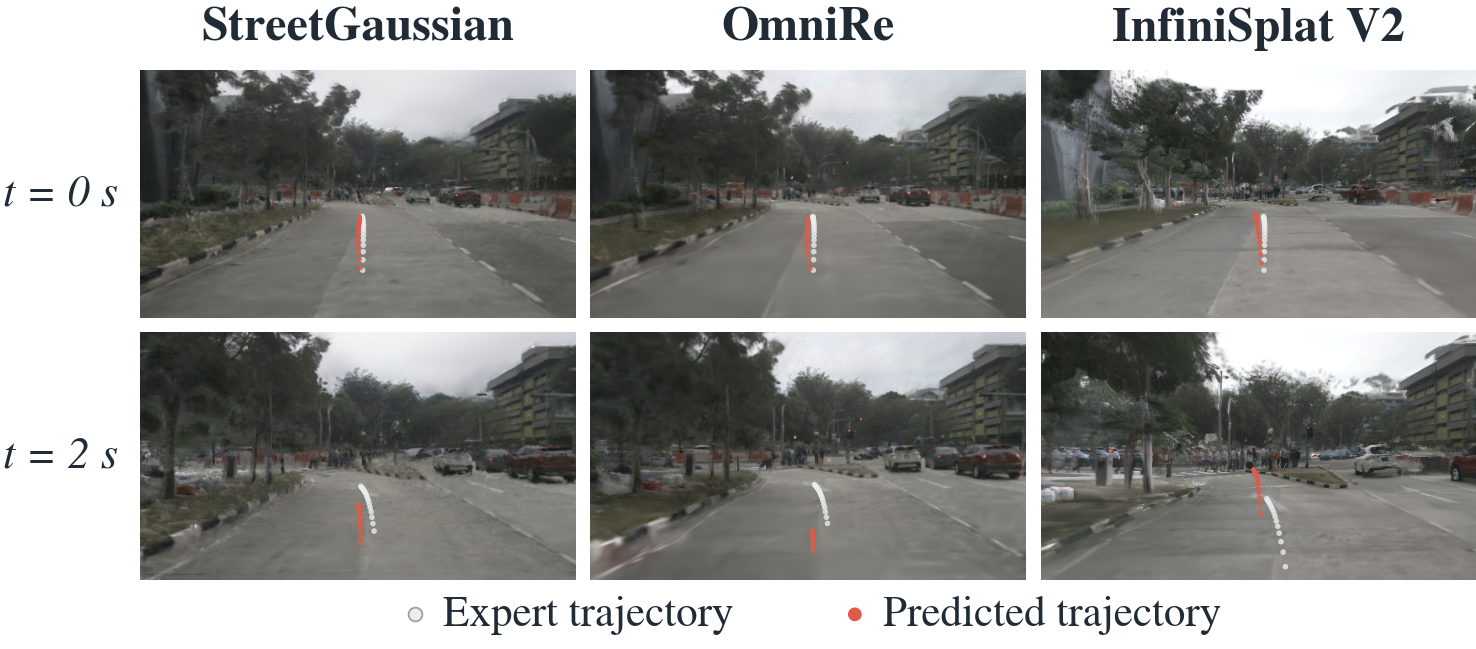}
    \caption{\textbf{UniAD with different Gaussian variants.}
    The rows show the simulated images at $t=0\,\mathrm{s}$ and $t=2\,\mathrm{s}$.
    Light dots show the expert trajectory and red dots show the predicted trajectory.}
    \label{fig:gaussian_integration}
\end{figure}

\PAR{Different Gaussian Integration}
Our renderer supports the integration of different Gaussian variants.
Figure~\ref{fig:gaussian_integration} shows closed-loop simulations of UniAD~\cite{uniad} in the same nuScenes~\cite{nuscenes} scene reconstructed with StreetGaussian~\cite{streetgs}, OmniRe~\cite{omnire}, and InfiniSplat V2~\cite{hu2026infinisplatv2}.

\subsection{Realistic Terrain Generation}
\label{sec:supp_terrain}

\begin{figure*}[!b]
    \centering
    \captionsetup{skip=6pt}
    \includegraphics[width=0.94\textwidth]{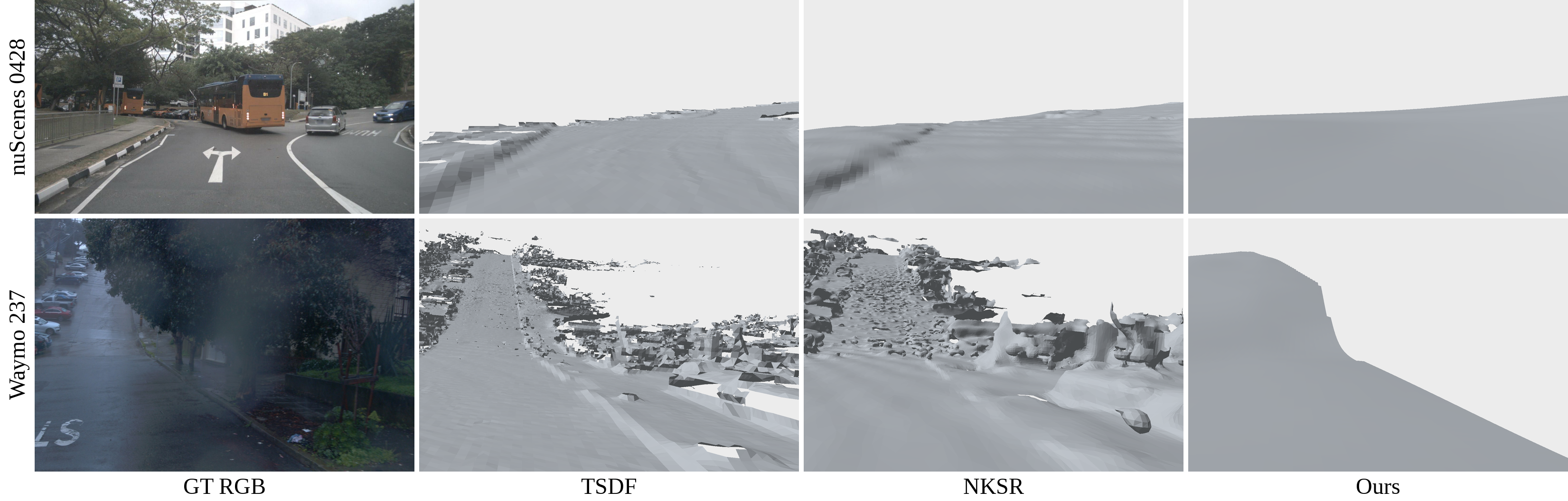}
    \caption{\textbf{Terrain comparison on the steepest scenes.}
    We visualize the meshes generated by different methods for the steepest selected scene in each dataset.
    The left column shows the first front-camera image.
    The other three columns show the meshes generated by the three methods, rendered from the same front-camera pose.
    }
    \label{fig:realistic_terrain_comparison}
\end{figure*}

\PAR{Terrain Generation Pipeline.}
For the physics simulation described in Sec.~\ref{sec:repr}, StreetWorld needs assets that faithfully reproduce real-world terrain.
Truncated signed distance field (TSDF) fusion~\cite{vizzo2022vdbfusion} and Neural Kernel Surface Reconstruction (NKSR)~\cite{huang2023nksr} can both generate terrain meshes from LiDAR point clouds. But both methods are sensitive to noise in the points and lack robustness. Although certain parameters can produce a smooth mesh in one scene, they leave artifacts in others.
The TSDF and NKSR columns of Fig.~\ref{fig:realistic_terrain_comparison} show examples of these failures.
The ripples in the nuScenes example and the bumps and dips in the Waymo example cause noticeable jolts as the simulated vehicle drives over them.
This lack of robustness makes both methods unsuitable for large-scale asset generation.

To address this issue, we implement a robust and lightweight ground mesh estimation algorithm.
We believe that using sparse coordinates from the ego vehicle and surrounding vehicles greatly reduces the effect of calibration noise and provides just enough information to fit the drivable road surface.
We collect the bottom-center points on the trajectories of the ego vehicle and other objects and the four bottom vertices of their bounding boxes at each frame.
We then downsample the collected points using cubic voxels with side lengths of 0.2 m, which further smooths the height samples.
We use the downsampled points to fit a smooth height field by a thin-plate spline.
A thin-plate spline can fit the irregularly spaced height samples directly. Its smoothing term can be used to reduce local height noise, and a quadratic term can be used to model gradual changes in road grade.
We then generate a terrain mesh by sampling the fitted surface on a 0.5 m grid and connecting neighboring grid points into triangles within the observed area.

\PAR{Evaluation.}
We evaluate how terrain meshes generated by different methods affect driving simulation.
We select TSDF fusion using VDBFusion~\cite{vizzo2022vdbfusion} and NKSR~\cite{huang2023nksr} as our baseline methods. Both use LiDAR point clouds as input.
For each dataset (nuScenes~\cite{nuscenes} and Waymo~\cite{waymo}), we select the 10 scenes with the largest sum of absolute elevation changes along the expert trajectory.
For each scene, we use iLQR to generate expert actions and simulate it in StreetWorld with each of the three meshes as the ground surface.

At each simulation step, we compare the recorded vehicle pitch with the expert pitch interpolated to the same timestamp. For each mesh and dataset, we report the 95th percentile (P95) of the absolute pitch difference over all simulated time steps.

Our mesh gives the lowest pitch error on both datasets (Tab.~\ref{tab:realistic_terrain_metrics}), with a larger improvement on Waymo. As shown in Fig.~\ref{fig:realistic_terrain_comparison}, the baseline meshes show ripples and scattered fragments in both datasets.
We use as little input data as possible and a simple fitting method to produce smooth, robust meshes.
Compared with the baselines, our meshes are better suited to autonomous driving simulation within limited areas on arbitrary terrain.

\begin{table}[!ht]
    \centering
    \caption{\textbf{Pitch error in driving simulation.} The table reports the 95th percentile of absolute pitch error in degrees. Lower is better.}
    \label{tab:realistic_terrain_metrics}
    \small
    \begin{tabular}{@{}l|rr@{}}
        \toprule
        Method & nuScenes & Waymo \\
        \midrule
        TSDF & 1.27 & 23.57 \\
        NKSR & 1.46 & 15.58 \\
        Ours & \textbf{0.63} & \textbf{0.99} \\
        \bottomrule
    \end{tabular}
\end{table}

\section{Agent's Components}
\label{sec:supp_agent_components}
\subsection{Components' Details}
\label{sec:supp_component_details}
\PAR{Observer.} Five built-in observer modules are provided. The main observer, the Gaussian Observer, is introduced in Sec.~\ref{sec:env}. We present the functions of the other observers.
1) Navigation Observer takes an HD map, the current location and the destination as inputs and outputs a navigation command (turn left, go straight, or turn right), which is mostly used by rule-based, planning-based or vision-language agents.
2) Self State Observer simulates automotive localization and motion sensors and exposes the kinematic states (position, velocity, heading, etc.) of the ego agent.
3) Surrounding State Observer is similar to Self State Observer and exposes the kinematic states of nearby agents to facilitate rule-based agents (\eg driven by IDM policies) and metric calculations.
4) We also provide an Assembly Observer to accommodate agents that take different combinations of observations as inputs, which allows users to flexibly combine multiple observers into a single observation space.

\begin{figure}[!t]
    \centering
    \includegraphics[width=\linewidth]{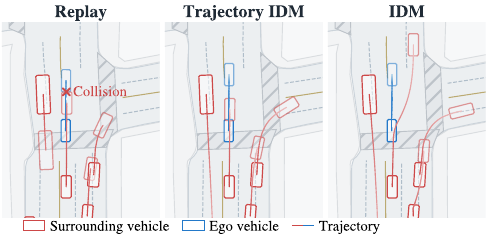}
    \caption{\textbf{Traffic policies in nuScenes scene 0104.} Red boxes mark surrounding vehicles and blue boxes mark the ego vehicle. Lines show vehicle trajectories. Dark and light boxes indicate the start (0~s) and end positions (5~s, or collision for Replay), respectively.}
    \label{fig:traffic_policy_comparison}
\end{figure}

\PAR{Policy.} We present the functions of the seven default policies.
1) Keyboard Policy takes game-based keyboard input and converts it into throttle, brake, and steering commands.
2) iLQR policy takes future waypoints as input and uses an iterative linear-quadratic regulator (iLQR) to convert them into control commands. Our iLQR implementation builds on HUGSIM~\cite{hugsim} and nuPlan~\cite{nuplan}. We fix some bugs in those solvers and make iLQR more robust to noisy waypoints.
3) PID policy converts waypoints into control commands using a proportional-integral-derivative (PID) controller.
4) Expert iLQR Policy converts expert trajectories into expert control commands using iLQR.
5) Replay Policy replays recorded trajectories from real-world datasets, reproducing the exact observed driving behaviors at their recorded timestamps.
6) Trajectory IDM Policy makes the vehicle follow a recorded trajectory. The vehicle speeds up or slows down based on its distance to the vehicle ahead and their speeds.
7) IDM Policy generates a route from the starting point to the destination based on the HD Map.
While driving, the policy considers the distance and speed of the vehicle ahead. It checks whether an alternative lane is available and whether that lane leads to the destination. It then checks whether conditions allow a safe lane change into that lane. It uses these conditions to decide whether to change lanes and overtake or continue following the vehicle ahead.
Users can easily adjust driving aggressiveness through our configuration system.
Fig.~\ref{fig:traffic_policy_comparison} shows the differences between Replay, Trajectory IDM, and IDM Policy. Replay reproduces the recorded traffic. Trajectory IDM follows the vehicle ahead conservatively. IDM can overtake when the vehicle ahead is too slow.

\subsection{Tracking Accuracy}
\label{sec:supp_tracking}
Tracking accuracy is critical because it indicates whether the tracking algorithm is consistent with the simulated vehicle dynamics, helping prevent tracking errors from affecting the closed-loop evaluation.
To evaluate the tracking accuracy, we compare our trajectory tracking algorithm with HUGSIM, AlpaSim~\cite{alpasim}, and nuPlan.
We use expert trajectories from the nuScenes subset of the StreetWorld benchmark as references. For each method, we input the trajectory from the current timestamp to 3 seconds ahead and compute the ADE between the reference trajectory and the simulated trajectory.
The simulated trajectories are generated in the respective dynamics equations or physics engines with a common simulation time step of 0.02\,s.

\begin{figure}[t]
    \centering
    \includegraphics[width=\linewidth]{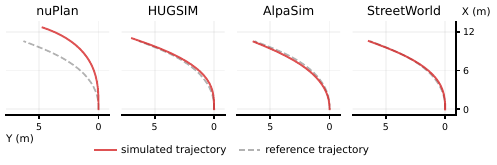}
    \caption{\textbf{Trajectory tracking comparison.} The simulated trajectories in the ego frame are drawn as red lines and the reference trajectories as grey dashes. $X$ points forward and $Y$ points left.}
    \label{fig:tracking_accuracy}
\end{figure}

As shown in Tab.~\ref{tab:tracking_accuracy}, our method's ADE is 32.1\% lower than AlpaSim's.
We build on nuPlan's \cite{nuplan} iLQR implementation and fix several tracking bugs, improving tracking accuracy and stability while reducing the sensitivity to waypoint noise.
Fig.~\ref{fig:tracking_accuracy} shows a classic turning case, where our method achieves more accurate tracking during the turn.

\begin{table}[t]
\centering
\footnotesize
\caption{\textbf{Tracking accuracy.} Lower is better.}
\label{tab:tracking_accuracy}
\setlength{\tabcolsep}{2pt}
\begin{tabularx}{\linewidth}{@{}l|*{4}{>{\centering\arraybackslash}X}@{}}
\toprule
Method & nuPlan~\cite{nuplan} & HUGSIM~\cite{hugsim} & AlpaSim~\cite{alpasim} & Ours \\
\midrule
ADE $\downarrow$ & 0.9115 & 0.5556 & 0.1376 & \textbf{0.0935} \\
\bottomrule
\end{tabularx}
\end{table}

\section{Metrics}
\label{sub:metric}
We define the six metrics used for the benchmark evaluation in Sec.~\ref{sec:ad_policy_evaluation}.
No-Collision (NC): We define a binary no-collision indicator over each episode. Let $\mathbf{1}\{\cdot\}$ denote the indicator function and $\text{collision}_t \in \{0,1\}$ indicate whether a collision occurs at timestep $t$. Over an episode of length $N$, the NC metric is:
\begin{equation}
    \text{NC} =
    \begin{cases}
    1, & \text{if } (\displaystyle \sum_{t=1}^{N} \mathbf{1}\{\text{collision}_t = 1\}) = 0,\\[4pt]0, & \text{otherwise.}
\end{cases}
\end{equation}

Drivable Area Compliance (DAC): At each timestep we compute the lateral deviation $d_t$ between the ego position and the closest point on the expert trajectory. Given a tolerance radius $d_{\text{th}}$, we mark a timestep as compliant if $d_t \le d_{\text{th}}$. The DAC metric is the fraction of compliant steps:
\begin{equation}
    \text{DAC} = \frac{1}{N} \sum_{t=1}^{N} \mathbf{1}\{ d_t \le d_{\text{th}} \}.
\end{equation}

Time-to-Collision (TTC): For each timestep, we examine surrounding agents and compute the expected minimal time-to-collision $\min \text{TTC}_t$ with respect to the ego vehicle, considering only approaching objects. A timestep is deemed safe if $\min \text{TTC}_t \ge T_{\text{th}}$, where $T_{\text{th}}$ is a safety threshold. Timesteps without any approaching object are treated as safe. The TTC metric is calculated by the following formula:
\begin{equation}
    \text{TTC} = \frac{1}{N} \sum_{t=1}^{N} \mathbf{1}\{ \min \text{TTC}_t \ge T_{\text{th}} \}.
\end{equation}

Comfort (COM): We quantify ride comfort using bounds on linear and angular accelerations. Let $|a_t|$ denote the magnitude of ego linear acceleration at timestep $t$, and $|\dot{\omega}_t|$ the magnitude of angular acceleration, approximated by finite differences of angular velocity. Given thresholds $a_{\text{th}}$ for linear acceleration and $\omega_{\text{th}}$ for angular acceleration, a timestep is considered comfortable if both quantities are at or below their respective thresholds. The comfort metric is defined as:
\begin{equation}
    \text{COM} = \frac{1}{N} \sum_{t=1}^{N} \mathbf{1}\{\, (|a_t| \le a_{\text{th}}) \ \land\ (|\dot{\omega}_t| \le \omega_{\text{th}}) \,\},
\end{equation}
which represents the fraction of timesteps whose dynamics fall within comfort limits.

Route Completion (RC): Route completion measures how much of the expert route is traversed by the ego vehicle. We project the final ego position onto the reference path and compute the progress along the path, denoted $L_{\text{ego}} \in [0, L_{\text{expert}}]$, where $L_{\text{expert}}$ is the total length of the expert route. The RC metric is then
\begin{equation}
    \text{RC} = \frac{L_{\text{ego}}}{L_{\text{expert}}}.
\end{equation}

\setcounter{dbltopnumber}{4}
\begin{table*}[!b]
\centering
\caption{\textbf{Results for straight driving or cruising.} Closed-loop scores (\%) on 169 scenarios. The cell colors indicate the \colorbox{colorfirst}{best}, \colorbox{colorsecond}{second best}, and \colorbox{colorthird}{third best} results, respectively.}
\label{tab:ad_behavior_straight_or_cruise}
\scriptsize
\setlength{\tabcolsep}{2pt}
\renewcommand{\arraystretch}{1.05}
\setlength{\extrarowheight}{0pt}
\begin{tabularx}{\textwidth}{@{}l|*{6}{>{\centering\arraybackslash}X}|*{6}{>{\centering\arraybackslash}X}}
\toprule
\multirow{2}{*}{AD policy} & \multicolumn{6}{c|}{Closed-loop: 2\,Hz} & \multicolumn{6}{c}{Closed-loop: 10\,Hz} \\
\cmidrule(lr){2-7}\cmidrule(lr){8-13}
 & RC$\uparrow$ & NC$\uparrow$ & DAC$\uparrow$ & TTC$\uparrow$ & COM$\uparrow$ & RE$\uparrow$ & RC$\uparrow$ & NC$\uparrow$ & DAC$\uparrow$ & TTC$\uparrow$ & COM$\uparrow$ & RE$\uparrow$ \\
\midrule
ST-P3~\cite{stp3} & \cellsecond{72.27} & 60.95 & 95.28 & 32.60 & 63.92 & 26.78 & \cellsecond{71.24} & \cellfirst{59.76} & 95.57 & 32.43 & 58.02 & 27.47 \\
VAD~\cite{vad} & 45.94 & \cellsecond{65.09} & 87.07 & 37.68 & 98.88 & \cellthird{42.50} & \cellthird{70.37} & 53.25 & 93.20 & 34.61 & \cellfirst{99.35} & \cellthird{56.80} \\
UniAD~\cite{uniad} & \cellfirst{72.97} & 55.62 & 90.71 & 26.43 & 79.51 & 38.03 & 68.63 & \cellsecond{54.44} & 89.14 & 28.29 & 43.76 & 55.91 \\
MomAD~\cite{momad} & 50.62 & 49.11 & 92.30 & 34.90 & 98.41 & 23.64 & 58.61 & 40.24 & \cellfirst{98.91} & 32.92 & 94.39 & 23.74 \\
SparseDrive~\cite{sparsedrive} & 54.90 & 37.87 & \cellsecond{97.80} & \cellthird{38.58} & 99.33 & 21.53 & 36.34 & 28.99 & \cellthird{97.11} & \cellfirst{39.13} & 94.75 & 14.71 \\
GenAD~\cite{genad} & 50.87 & \cellthird{63.31} & 89.43 & 28.22 & \cellsecond{99.54} & \cellfirst{49.27} & \cellfirst{73.24} & \cellfirst{59.76} & 91.65 & 34.17 & 96.76 & \cellsecond{57.36} \\
Epona~\cite{epona} & 55.83 & \cellfirst{68.05} & 83.22 & 32.19 & 97.47 & 33.58 & 43.16 & 35.50 & 89.36 & 33.88 & \cellsecond{99.31} & 22.15 \\
OpenDriveVLA~\cite{opendrivevla} & \cellthird{60.66} & 51.48 & 86.41 & 27.27 & 87.10 & \cellsecond{47.48} & 65.16 & \cellthird{53.85} & 89.23 & 27.22 & 17.74 & \cellfirst{57.50} \\
DiffusionDrive~\cite{diffusiondrive} & 50.57 & 36.69 & \cellfirst{98.10} & \cellfirst{43.71} & \cellthird{99.48} & 19.72 & 34.16 & 25.44 & 95.80 & \cellthird{35.77} & 91.43 & 15.91 \\
AutoVLA~\cite{autovla} & 49.47 & 39.05 & \cellthird{96.75} & \cellsecond{42.93} & \cellfirst{99.68} & 15.86 & 57.46 & 36.69 & \cellsecond{98.82} & \cellsecond{38.70} & \cellthird{97.47} & 22.10 \\
\bottomrule
\end{tabularx}
\end{table*}

\begin{table*}[!b]
\centering
\caption{\textbf{Results for turning.} Closed-loop scores (\%) on 159 scenarios.}
\label{tab:ad_behavior_turn}
\scriptsize
\setlength{\tabcolsep}{2pt}
\renewcommand{\arraystretch}{1.05}
\setlength{\extrarowheight}{0pt}
\begin{tabularx}{\textwidth}{@{}l|*{6}{>{\centering\arraybackslash}X}|*{6}{>{\centering\arraybackslash}X}}
\toprule
\multirow{2}{*}{AD policy} & \multicolumn{6}{c|}{Closed-loop: 2\,Hz} & \multicolumn{6}{c}{Closed-loop: 10\,Hz} \\
\cmidrule(lr){2-7}\cmidrule(lr){8-13}
 & RC$\uparrow$ & NC$\uparrow$ & DAC$\uparrow$ & TTC$\uparrow$ & COM$\uparrow$ & RE$\uparrow$ & RC$\uparrow$ & NC$\uparrow$ & DAC$\uparrow$ & TTC$\uparrow$ & COM$\uparrow$ & RE$\uparrow$ \\
\midrule
ST-P3~\cite{stp3} & \cellthird{58.91} & 59.12 & \cellfirst{90.70} & 41.54 & 61.18 & 17.48 & \cellsecond{57.12} & 57.86 & 91.03 & 43.02 & 55.65 & 18.23 \\
VAD~\cite{vad} & 45.54 & 61.01 & \cellthird{89.47} & 41.82 & \cellfirst{98.90} & \cellsecond{30.62} & 46.96 & \cellthird{61.01} & 90.60 & 35.58 & \cellfirst{99.44} & \cellsecond{36.40} \\
UniAD~\cite{uniad} & 51.46 & \cellsecond{67.92} & 84.23 & 36.14 & 64.63 & 24.96 & 45.52 & \cellsecond{62.26} & 89.14 & 30.75 & 15.58 & \cellthird{34.60} \\
MomAD~\cite{momad} & 54.12 & 55.35 & 86.67 & 43.05 & 90.06 & 19.79 & \cellfirst{64.53} & 50.31 & \cellthird{93.50} & 42.20 & 96.19 & 19.32 \\
SparseDrive~\cite{sparsedrive} & \cellsecond{59.41} & 52.83 & 89.15 & \cellthird{43.22} & 94.21 & 18.01 & 41.88 & 39.62 & \cellsecond{93.95} & \cellthird{48.79} & 98.10 & 12.04 \\
GenAD~\cite{genad} & 43.64 & \cellthird{62.26} & 86.76 & 29.88 & \cellsecond{98.78} & \cellfirst{33.57} & 48.33 & \cellfirst{63.52} & 89.78 & 33.60 & 98.82 & \cellfirst{37.17} \\
Epona~\cite{epona} & 58.89 & \cellfirst{76.10} & 81.11 & 41.79 & 92.71 & 24.41 & 47.75 & 52.20 & 90.00 & \cellsecond{48.80} & \cellsecond{99.25} & 15.68 \\
OpenDriveVLA~\cite{opendrivevla} & 43.83 & 60.38 & 85.48 & 35.19 & 89.89 & \cellthird{27.51} & 46.03 & \cellsecond{62.26} & 88.48 & 32.42 & 11.84 & 34.37 \\
DiffusionDrive~\cite{diffusiondrive} & 57.04 & 47.17 & 89.36 & \cellsecond{50.75} & 96.00 & 16.99 & 39.36 & 40.88 & 92.23 & \cellfirst{49.05} & 96.68 & 12.11 \\
AutoVLA~\cite{autovla} & \cellfirst{59.47} & 52.83 & \cellsecond{90.04} & \cellfirst{52.06} & \cellthird{98.03} & 13.68 & \cellthird{48.56} & 42.77 & \cellfirst{94.12} & 47.02 & \cellthird{99.15} & 15.68 \\
\bottomrule
\end{tabularx}
\end{table*}

Route Efficiency (RE) is the mean route-progress speed normalized by the speed limit of 80\,km/h.
\begin{equation}
    \mathrm{RE} = \frac{s(t_{\mathrm{end}})-s(t_{\mathrm{start}})}{v_{\mathrm{lim}}\,(t_{\mathrm{end}}-t_{\mathrm{start}})},
\end{equation}
where $s(t)$ is the ego vehicle's progress along the reference route, $t_{\mathrm{start}}$ and $t_{\mathrm{end}}$ delimit the evaluated interval, and $v_{\mathrm{lim}}=80\,\mathrm{km/h}$.

For AD policies that require warm-up steps, such as Epona and AutoVLA, we allow the ego vehicle to be driven by the expert policy during warm-up. However, the ego vehicle may reach the destination before the AD policy takes control, causing the episode to terminate without any steps for policy evaluation. We exclude these episodes when evaluating the AD policies.

\section{AD Performance on Different Tasks}
\label{sec:supp_ad_tasks}

We further break down the results in Tab.~\ref{tab:ad_policy_benchmark} by scenario category. In this section, we group scenarios into eight categories based on the expert ego vehicle's driving behavior: straight driving or cruising, turning, waiting or stopping, car following, lane changing or merging, overtaking, avoidance or deviation, and other/unknown. StreetWorld also supports breakdowns by other scenario attributes, including road context, traffic density, and weather. Complete category-wise benchmark results are available on our project page.

\begin{table*}[!t]
\centering
\caption{\textbf{Results for waiting or stopping.} Closed-loop scores (\%) on 152 scenarios.}
\label{tab:ad_behavior_wait_or_stop}
\scriptsize
\setlength{\tabcolsep}{2pt}
\renewcommand{\arraystretch}{1.05}
\setlength{\extrarowheight}{0pt}
\begin{tabularx}{\textwidth}{@{}l|*{6}{>{\centering\arraybackslash}X}|*{6}{>{\centering\arraybackslash}X}}
\toprule
\multirow{2}{*}{AD policy} & \multicolumn{6}{c|}{Closed-loop: 2\,Hz} & \multicolumn{6}{c}{Closed-loop: 10\,Hz} \\
\cmidrule(lr){2-7}\cmidrule(lr){8-13}
 & RC$\uparrow$ & NC$\uparrow$ & DAC$\uparrow$ & TTC$\uparrow$ & COM$\uparrow$ & RE$\uparrow$ & RC$\uparrow$ & NC$\uparrow$ & DAC$\uparrow$ & TTC$\uparrow$ & COM$\uparrow$ & RE$\uparrow$ \\
\midrule
ST-P3~\cite{stp3} & \cellfirst{63.38} & \cellfirst{81.58} & 96.52 & 42.86 & 76.73 & 13.10 & \cellfirst{67.29} & \cellfirst{77.63} & 95.98 & 40.37 & 69.24 & 14.34 \\
VAD~\cite{vad} & \cellsecond{61.47} & 71.71 & 94.42 & 44.73 & \cellthird{99.43} & \cellsecond{21.77} & \cellsecond{65.40} & 67.76 & 95.66 & 36.39 & \cellfirst{98.03} & \cellthird{25.09} \\
UniAD~\cite{uniad} & 57.91 & 73.68 & 96.25 & 36.13 & 69.34 & 19.25 & 63.87 & 63.82 & 95.70 & 34.37 & 34.91 & \cellsecond{25.31} \\
MomAD~\cite{momad} & 56.04 & \cellthird{74.34} & 96.30 & 42.05 & 99.02 & 13.35 & 60.14 & 66.45 & \cellsecond{98.54} & \cellthird{46.09} & 97.00 & 11.71 \\
SparseDrive~\cite{sparsedrive} & 53.92 & 69.08 & \cellthird{97.09} & \cellthird{46.02} & 98.83 & 11.02 & 49.24 & 55.26 & \cellthird{98.23} & \cellfirst{47.88} & 97.04 & 8.49 \\
GenAD~\cite{genad} & 55.07 & 63.16 & 94.99 & 36.49 & \cellfirst{100.00} & \cellfirst{23.22} & 64.21 & 64.47 & 95.74 & 36.81 & 96.94 & 25.03 \\
Epona~\cite{epona} & 42.24 & \cellsecond{80.92} & 91.14 & 40.17 & 97.70 & 14.77 & 56.41 & \cellthird{75.00} & 93.52 & 45.37 & \cellsecond{97.54} & 12.00 \\
OpenDriveVLA~\cite{opendrivevla} & \cellthird{59.17} & 68.42 & 92.99 & 38.06 & 90.66 & \cellthird{20.44} & \cellthird{64.75} & 69.08 & 94.87 & 34.15 & 28.74 & \cellfirst{25.50} \\
DiffusionDrive~\cite{diffusiondrive} & 52.15 & 61.18 & \cellfirst{97.70} & \cellsecond{50.41} & 98.75 & 9.81 & 47.03 & 53.29 & 97.08 & \cellsecond{47.63} & 96.00 & 8.49 \\
AutoVLA~\cite{autovla} & 48.74 & 69.08 & \cellsecond{97.46} & \cellfirst{50.65} & \cellsecond{99.80} & 9.05 & 56.49 & \cellsecond{75.66} & \cellfirst{98.76} & 46.01 & \cellthird{97.29} & 11.53 \\
\bottomrule
\end{tabularx}
\end{table*}

\begin{table*}[!t]
\centering
\caption{\textbf{Results for car following.} Closed-loop scores (\%) on 34 scenarios.}
\label{tab:ad_behavior_follow}
\scriptsize
\setlength{\tabcolsep}{2pt}
\renewcommand{\arraystretch}{1.05}
\setlength{\extrarowheight}{0pt}
\begin{tabularx}{\textwidth}{@{}l|*{6}{>{\centering\arraybackslash}X}|*{6}{>{\centering\arraybackslash}X}}
\toprule
\multirow{2}{*}{AD policy} & \multicolumn{6}{c|}{Closed-loop: 2\,Hz} & \multicolumn{6}{c}{Closed-loop: 10\,Hz} \\
\cmidrule(lr){2-7}\cmidrule(lr){8-13}
 & RC$\uparrow$ & NC$\uparrow$ & DAC$\uparrow$ & TTC$\uparrow$ & COM$\uparrow$ & RE$\uparrow$ & RC$\uparrow$ & NC$\uparrow$ & DAC$\uparrow$ & TTC$\uparrow$ & COM$\uparrow$ & RE$\uparrow$ \\
\midrule
ST-P3~\cite{stp3} & \cellfirst{69.97} & \cellsecond{52.94} & \cellfirst{98.95} & 31.81 & 64.54 & 24.40 & \cellfirst{57.56} & \cellfirst{32.35} & 96.89 & 32.02 & 60.29 & 24.37 \\
VAD~\cite{vad} & 34.92 & 29.41 & 93.53 & 32.25 & 98.78 & \cellthird{37.98} & 42.14 & 20.59 & 96.11 & 27.04 & \cellfirst{100.00} & \cellthird{47.09} \\
UniAD~\cite{uniad} & \cellsecond{61.91} & \cellthird{47.06} & 91.78 & 29.75 & 73.57 & 33.21 & 39.36 & 17.65 & 92.82 & 24.04 & 23.46 & 45.94 \\
MomAD~\cite{momad} & 47.45 & 29.41 & 93.70 & \cellthird{35.71} & 99.11 & 21.68 & \cellsecond{55.42} & \cellfirst{32.35} & \cellfirst{98.34} & 32.63 & 96.29 & 22.30 \\
SparseDrive~\cite{sparsedrive} & \cellthird{50.58} & 29.41 & \cellsecond{97.80} & 30.31 & \cellsecond{99.46} & 21.39 & 36.22 & 23.53 & 97.25 & \cellfirst{47.22} & 98.17 & 13.52 \\
GenAD~\cite{genad} & 36.54 & 26.47 & 94.65 & 19.38 & \cellthird{99.17} & \cellfirst{42.16} & 41.77 & 14.71 & 96.71 & 23.17 & \cellfirst{100.00} & \cellfirst{48.39} \\
Epona~\cite{epona} & 46.75 & \cellfirst{67.65} & 81.00 & 33.41 & 97.18 & 29.23 & 37.75 & \cellsecond{29.41} & 91.44 & \cellthird{37.37} & \cellsecond{99.30} & 19.05 \\
OpenDriveVLA~\cite{opendrivevla} & 43.97 & 35.29 & 89.20 & 28.25 & 90.62 & \cellsecond{38.79} & 39.68 & \cellthird{26.47} & 92.88 & 25.23 & 13.63 & \cellsecond{47.26} \\
DiffusionDrive~\cite{diffusiondrive} & 45.16 & 32.35 & \cellthird{97.79} & \cellsecond{41.55} & 99.13 & 17.70 & 28.90 & 14.71 & \cellthird{97.88} & \cellsecond{41.66} & 96.69 & 13.94 \\
AutoVLA~\cite{autovla} & 46.34 & 41.18 & 97.47 & \cellfirst{43.76} & \cellfirst{99.98} & 15.39 & \cellthird{51.28} & \cellfirst{32.35} & \cellsecond{97.92} & 35.74 & \cellthird{98.90} & 21.49 \\
\bottomrule
\end{tabularx}
\end{table*}

\begin{table*}[!t]
\centering
\caption{\textbf{Results for lane changing or merging.} Closed-loop scores (\%) on 16 scenarios.}
\label{tab:ad_behavior_lane_change_or_merge}
\scriptsize
\setlength{\tabcolsep}{2pt}
\renewcommand{\arraystretch}{1.05}
\setlength{\extrarowheight}{0pt}
\begin{tabularx}{\textwidth}{@{}l|*{6}{>{\centering\arraybackslash}X}|*{6}{>{\centering\arraybackslash}X}}
\toprule
\multirow{2}{*}{AD policy} & \multicolumn{6}{c|}{Closed-loop: 2\,Hz} & \multicolumn{6}{c}{Closed-loop: 10\,Hz} \\
\cmidrule(lr){2-7}\cmidrule(lr){8-13}
 & RC$\uparrow$ & NC$\uparrow$ & DAC$\uparrow$ & TTC$\uparrow$ & COM$\uparrow$ & RE$\uparrow$ & RC$\uparrow$ & NC$\uparrow$ & DAC$\uparrow$ & TTC$\uparrow$ & COM$\uparrow$ & RE$\uparrow$ \\
\midrule
ST-P3~\cite{stp3} & \cellsecond{70.54} & \cellthird{50.00} & 96.85 & 33.66 & 66.78 & 19.47 & \cellthird{68.45} & \cellsecond{50.00} & \cellsecond{99.09} & 34.63 & 56.49 & 20.90 \\
VAD~\cite{vad} & 41.12 & 31.25 & 94.00 & \cellthird{40.53} & 99.31 & \cellthird{32.13} & 65.24 & \cellthird{37.50} & 92.11 & 26.87 & \cellfirst{100.00} & \cellthird{40.86} \\
UniAD~\cite{uniad} & \cellthird{65.17} & 31.25 & \cellfirst{98.11} & 16.69 & 72.84 & \cellsecond{32.15} & \cellsecond{71.28} & 31.25 & 97.82 & 24.77 & 33.30 & \cellsecond{41.81} \\
MomAD~\cite{momad} & 52.27 & 37.50 & 93.11 & 36.70 & 97.19 & 19.80 & \cellfirst{71.68} & \cellfirst{56.25} & \cellfirst{99.81} & \cellthird{37.86} & 95.83 & 18.70 \\
SparseDrive~\cite{sparsedrive} & 55.29 & 31.25 & \cellthird{97.20} & \cellsecond{41.04} & \cellthird{99.47} & 17.56 & 44.31 & 25.00 & \cellthird{98.94} & 33.39 & 99.28 & 10.94 \\
GenAD~\cite{genad} & 48.54 & 37.50 & 92.69 & 24.20 & \cellfirst{100.00} & \cellfirst{36.83} & 65.79 & \cellthird{37.50} & 93.12 & 25.93 & \cellfirst{100.00} & \cellfirst{42.31} \\
Epona~\cite{epona} & 56.48 & \cellfirst{75.00} & 83.56 & 30.85 & 97.47 & 23.69 & 49.16 & \cellthird{37.50} & 89.95 & \cellfirst{43.14} & \cellsecond{99.77} & 15.39 \\
OpenDriveVLA~\cite{opendrivevla} & 52.84 & 25.00 & 94.35 & 19.36 & 82.36 & 30.25 & 58.33 & 25.00 & 95.37 & 22.32 & 13.90 & 40.05 \\
DiffusionDrive~\cite{diffusiondrive} & \cellfirst{71.23} & \cellsecond{56.25} & \cellsecond{97.90} & \cellfirst{44.00} & \cellfirst{100.00} & 17.37 & 45.96 & 25.00 & 98.48 & 36.21 & 95.96 & 12.26 \\
AutoVLA~\cite{autovla} & 49.32 & 25.00 & 93.53 & 39.41 & \cellsecond{99.82} & 12.14 & 47.34 & \cellthird{37.50} & 98.84 & \cellsecond{42.82} & \cellthird{99.73} & 13.26 \\
\bottomrule
\end{tabularx}
\end{table*}

\begin{table*}[!t]
\centering
\caption{\textbf{Results for overtaking.} Closed-loop scores (\%) on 22 scenarios.}
\label{tab:ad_behavior_overtake}
\scriptsize
\setlength{\tabcolsep}{2pt}
\renewcommand{\arraystretch}{1.05}
\setlength{\extrarowheight}{0pt}
\begin{tabularx}{\textwidth}{@{}l|*{6}{>{\centering\arraybackslash}X}|*{6}{>{\centering\arraybackslash}X}}
\toprule
\multirow{2}{*}{AD policy} & \multicolumn{6}{c|}{Closed-loop: 2\,Hz} & \multicolumn{6}{c}{Closed-loop: 10\,Hz} \\
\cmidrule(lr){2-7}\cmidrule(lr){8-13}
 & RC$\uparrow$ & NC$\uparrow$ & DAC$\uparrow$ & TTC$\uparrow$ & COM$\uparrow$ & RE$\uparrow$ & RC$\uparrow$ & NC$\uparrow$ & DAC$\uparrow$ & TTC$\uparrow$ & COM$\uparrow$ & RE$\uparrow$ \\
\midrule
ST-P3~\cite{stp3} & \cellfirst{68.51} & \cellsecond{59.09} & 95.82 & 35.94 & 65.81 & 20.43 & \cellsecond{61.34} & \cellfirst{50.00} & 97.22 & 33.39 & 61.53 & 22.23 \\
VAD~\cite{vad} & 46.59 & \cellthird{45.45} & 94.34 & 34.13 & \cellthird{99.65} & \cellsecond{34.49} & 48.52 & 22.73 & \cellfirst{97.99} & 24.16 & \cellfirst{100.00} & \cellsecond{43.35} \\
UniAD~\cite{uniad} & \cellsecond{56.69} & 31.82 & 95.31 & 24.33 & 63.72 & 31.63 & 52.73 & 22.73 & 96.21 & 23.00 & 20.64 & \cellthird{41.42} \\
MomAD~\cite{momad} & 53.06 & 36.36 & 94.26 & 33.80 & 98.21 & 20.49 & 52.95 & 18.18 & 97.63 & 42.76 & 93.78 & 18.89 \\
SparseDrive~\cite{sparsedrive} & 49.80 & 36.36 & \cellthird{95.98} & \cellthird{44.28} & 94.19 & 17.05 & 41.86 & \cellsecond{36.36} & \cellsecond{97.99} & \cellfirst{51.06} & 96.75 & 11.69 \\
GenAD~\cite{genad} & 47.66 & 40.91 & 95.10 & 18.76 & \cellfirst{100.00} & \cellfirst{38.36} & 50.62 & \cellthird{27.27} & \cellthird{97.70} & 22.08 & \cellfirst{100.00} & \cellfirst{43.93} \\
Epona~\cite{epona} & \cellthird{55.39} & \cellfirst{63.64} & 83.50 & 26.44 & 98.02 & 25.24 & \cellthird{57.01} & \cellsecond{36.36} & 96.29 & \cellthird{46.72} & \cellsecond{99.89} & 18.26 \\
OpenDriveVLA~\cite{opendrivevla} & 51.46 & 40.91 & 92.10 & 24.88 & 89.93 & \cellthird{34.04} & 49.47 & \cellsecond{36.36} & 94.43 & 24.18 & 11.66 & 40.10 \\
DiffusionDrive~\cite{diffusiondrive} & 50.27 & 36.36 & \cellsecond{96.76} & \cellfirst{52.30} & 97.33 & 15.67 & 40.50 & \cellsecond{36.36} & 95.54 & \cellsecond{51.03} & 97.72 & 12.49 \\
AutoVLA~\cite{autovla} & 51.20 & 31.82 & \cellfirst{99.27} & \cellsecond{47.46} & \cellsecond{99.91} & 13.90 & \cellfirst{62.54} & \cellsecond{36.36} & 97.20 & 46.21 & \cellthird{98.10} & 16.55 \\
\bottomrule
\end{tabularx}
\end{table*}

\twocolumn[
    \begin{minipage}{\textwidth}
\captionsetup{type=table}
\centering
\caption{\textbf{Results for avoidance or deviation.} Closed-loop scores (\%) on 10 scenarios.}
\label{tab:ad_behavior_avoid_or_deviate}
\scriptsize
\setlength{\tabcolsep}{2pt}
\renewcommand{\arraystretch}{1.05}
\setlength{\extrarowheight}{0pt}
\begin{tabularx}{\textwidth}{@{}l|*{6}{>{\centering\arraybackslash}X}|*{6}{>{\centering\arraybackslash}X}}
\toprule
\multirow{2}{*}{AD policy} & \multicolumn{6}{c|}{Closed-loop: 2\,Hz} & \multicolumn{6}{c}{Closed-loop: 10\,Hz} \\
\cmidrule(lr){2-7}\cmidrule(lr){8-13}
 & RC$\uparrow$ & NC$\uparrow$ & DAC$\uparrow$ & TTC$\uparrow$ & COM$\uparrow$ & RE$\uparrow$ & RC$\uparrow$ & NC$\uparrow$ & DAC$\uparrow$ & TTC$\uparrow$ & COM$\uparrow$ & RE$\uparrow$ \\
\midrule
ST-P3~\cite{stp3} & \cellfirst{73.30} & \cellthird{60.00} & \cellsecond{95.29} & 32.81 & 62.70 & 22.12 & 61.00 & 50.00 & 94.07 & 27.05 & 52.40 & 26.85 \\
VAD~\cite{vad} & 47.64 & \cellfirst{80.00} & 85.42 & 35.43 & \cellthird{98.57} & 32.00 & \cellsecond{71.79} & \cellfirst{80.00} & 92.07 & 35.47 & \cellfirst{100.00} & 37.93 \\
UniAD~\cite{uniad} & 58.24 & 50.00 & 89.66 & 11.77 & 59.07 & \cellsecond{34.07} & \cellthird{67.34} & \cellthird{60.00} & 88.76 & 21.49 & 33.86 & \cellthird{40.22} \\
MomAD~\cite{momad} & 47.80 & 40.00 & 94.80 & 31.95 & 97.14 & 19.00 & 64.57 & 40.00 & \cellsecond{95.71} & 34.00 & 93.99 & 20.79 \\
SparseDrive~\cite{sparsedrive} & \cellsecond{71.49} & \cellthird{60.00} & \cellfirst{96.88} & \cellthird{39.09} & 98.32 & 19.30 & 51.70 & \cellthird{60.00} & 92.82 & \cellsecond{50.51} & 90.07 & 12.89 \\
GenAD~\cite{genad} & 45.14 & \cellthird{60.00} & 92.08 & 16.76 & \cellfirst{100.00} & \cellfirst{35.63} & \cellfirst{76.79} & \cellsecond{70.00} & 90.66 & 31.87 & \cellfirst{100.00} & \cellsecond{40.45} \\
Epona~\cite{epona} & 56.27 & \cellsecond{70.00} & 91.09 & 29.85 & 95.64 & 23.63 & 45.78 & 40.00 & 90.96 & \cellthird{39.67} & \cellsecond{99.10} & 15.28 \\
OpenDriveVLA~\cite{opendrivevla} & \cellthird{60.48} & \cellsecond{70.00} & 91.06 & 27.67 & 83.17 & \cellthird{34.00} & 63.68 & \cellthird{60.00} & 90.22 & 19.33 & 12.99 & \cellfirst{42.67} \\
DiffusionDrive~\cite{diffusiondrive} & 53.26 & 50.00 & \cellthird{95.17} & \cellsecond{56.34} & 97.80 & 17.10 & 38.74 & 30.00 & \cellthird{95.58} & \cellfirst{54.09} & 89.69 & 11.74 \\
AutoVLA~\cite{autovla} & 56.84 & \cellthird{60.00} & 94.93 & \cellfirst{61.91} & \cellsecond{99.48} & 11.91 & 53.52 & \cellthird{60.00} & \cellfirst{99.43} & 25.08 & \cellthird{96.57} & 20.94 \\
\bottomrule
\end{tabularx}
\end{minipage}

    \par\bigskip
    \begin{minipage}{\textwidth}
\captionsetup{type=table}
\centering
\caption{\textbf{Results for other or unknown behaviors.} Closed-loop scores (\%) on 88 scenarios.}
\label{tab:ad_behavior_other_unknown}
\scriptsize
\setlength{\tabcolsep}{2pt}
\renewcommand{\arraystretch}{1.05}
\setlength{\extrarowheight}{0pt}
\begin{tabularx}{\textwidth}{@{}l|*{6}{>{\centering\arraybackslash}X}|*{6}{>{\centering\arraybackslash}X}}
\toprule
\multirow{2}{*}{AD policy} & \multicolumn{6}{c|}{Closed-loop: 2\,Hz} & \multicolumn{6}{c}{Closed-loop: 10\,Hz} \\
\cmidrule(lr){2-7}\cmidrule(lr){8-13}
 & RC$\uparrow$ & NC$\uparrow$ & DAC$\uparrow$ & TTC$\uparrow$ & COM$\uparrow$ & RE$\uparrow$ & RC$\uparrow$ & NC$\uparrow$ & DAC$\uparrow$ & TTC$\uparrow$ & COM$\uparrow$ & RE$\uparrow$ \\
\midrule
ST-P3~\cite{stp3} & \cellthird{47.32} & \cellthird{59.09} & 91.40 & 33.28 & 57.21 & 18.38 & \cellthird{49.09} & \cellthird{51.14} & 92.54 & 33.46 & 45.42 & 19.67 \\
VAD~\cite{vad} & 39.30 & \cellsecond{67.05} & 87.75 & \cellfirst{44.45} & 97.36 & 28.71 & 48.65 & \cellfirst{54.55} & 94.01 & 29.09 & \cellfirst{98.86} & \cellsecond{40.10} \\
UniAD~\cite{uniad} & 41.96 & 48.86 & 93.98 & 31.97 & 67.42 & \cellthird{30.20} & 43.85 & \cellthird{51.14} & 93.27 & 25.88 & 22.95 & 39.05 \\
MomAD~\cite{momad} & 40.68 & 50.00 & 92.58 & 33.34 & 96.09 & 18.30 & \cellfirst{52.11} & 50.00 & \cellfirst{97.23} & 31.15 & 89.91 & 19.79 \\
SparseDrive~\cite{sparsedrive} & \cellsecond{50.81} & 52.27 & \cellsecond{95.23} & 31.96 & 97.19 & 18.15 & 36.95 & 38.64 & 96.49 & \cellsecond{40.68} & 93.00 & 13.13 \\
GenAD~\cite{genad} & 39.36 & \cellthird{59.09} & 89.68 & 29.28 & \cellfirst{100.00} & \cellfirst{34.99} & \cellsecond{49.23} & 50.00 & 94.73 & 25.13 & \cellfirst{98.86} & \cellfirst{41.56} \\
Epona~\cite{epona} & 44.01 & \cellfirst{71.59} & 84.23 & 34.13 & \cellthird{98.72} & 22.07 & 44.42 & 46.59 & 93.81 & 37.13 & \cellsecond{98.14} & 16.27 \\
OpenDriveVLA~\cite{opendrivevla} & 42.03 & 55.68 & 89.00 & 30.77 & 87.47 & \cellsecond{30.95} & 43.74 & \cellsecond{52.27} & 93.30 & 26.63 & 13.71 & \cellthird{39.14} \\
DiffusionDrive~\cite{diffusiondrive} & \cellfirst{51.47} & 47.73 & \cellfirst{96.19} & \cellthird{38.14} & 97.38 & 16.85 & 36.93 & 42.05 & \cellthird{96.54} & \cellthird{38.63} & 89.50 & 14.19 \\
AutoVLA~\cite{autovla} & 45.32 & 52.27 & \cellthird{94.01} & \cellsecond{43.78} & \cellsecond{99.88} & 13.41 & 40.33 & 45.45 & \cellsecond{96.85} & \cellfirst{46.42} & \cellthird{96.07} & 15.17 \\
\bottomrule
\end{tabularx}
\end{minipage}

    \par\bigskip
]

\end{document}